\pdfoutput=1
\documentclass[11pt]{article}
\usepackage[font=libertinus,citestyle=numeric]{kurbanlab}
\graphicspath{{figures/}}
\newcommand{\FDP}{\mathrm{FDP}}
\newcommand{\FDR}{\mathrm{FDR}}
\newcommand{\one}{\mathbf{1}}
\newcommand{\method}{AuditMatML}

\algrenewcommand\algorithmicrequire{\textbf{Input}}
\algrenewcommand\algorithmicensure{\textbf{Output}}
\DeclareAffiliation{tamu}{Department of Electrical and Computer Engineering, Texas A\&M University, College Station, Texas, USA}
\DeclareAffiliation{tamuq}{Department of Electrical and Computer Engineering, Texas A\&M University at Qatar, Doha, Qatar}
\DeclareAffiliation{ankara}{Department of Prosthetics and Orthotics, Ankara University, Ankara, Turkey}
\DeclareAffiliation{hbku}{College of Science and Engineering, Hamad Bin Khalifa University, Doha, Qatar}

\title{Trustworthy materials discovery from machine learning at a fraction of ab initio cost}
\RunningTitle{Trustworthy materials discovery from machine learning}
\Author[orcid=0000-0002-1458-302X]{Can Polat}{tamu}
\Author[corresponding=kurbanm@ankara.edu.tr,orcid=0000-0002-7263-0234]{Mustafa Kurban}{tamuq,ankara}
\Author[orcid=0000-0001-9069-770X]{Erchin Serpedin}{tamu}
\Author[corresponding=hkurban@hbku.edu.qa,orcid=0000-0003-3142-2866]{Hasan Kurban}{hbku}
\CodeURL{https://github.com/KurbanIntelligenceLab/AuditMatML}
\Keywords{computational materials discovery, conformal selection, false discovery rate, machine-learned interatomic potentials, density functional theory}
\begin{document}
\maketitle
\begin{abstract}
Machine learning now ranks millions of candidate materials and molecules, outpacing ab initio verification. Yet accurate rankings alone cannot determine how to allocate a limited verification budget while controlling false discoveries. Here we introduce \method{}, an adaptive conformal framework combining pilot-guided screening with a fresh target-pool audit to control the false discovery rate (FDR). Across an evaluation spanning 1.27 million candidate entries in crystals, catalysts, frameworks, molecules and proteins, \method{} achieved state-of-the-art performance in comparison with ten alternatives, attaining the highest mean certified recall among FDR-controlling procedures and reaching $97.7$--$100\%$ of empirical oracle-screen recall. By accounting for competing crystal phases and differences in energy references, \method{} connects statistical error control to reliable stability assessment. In a campaign evaluating crystal structures predicted by GNoME, \method{} confirmed 335 previously unverified stable crystals versus 21 for historical-prior screening, with the audit accounting for $17\%$ of total audit-and-verification compute, enabling reliable AI-driven discovery.
\end{abstract}
\printkeywords

\section*{Introduction}

Discovering functional crystals, heterogeneous catalysts and bioactive molecules increasingly depends on screening vast candidate spaces before committing scarce quantum-mechanical or experimental resources~\cite{tran2018active}. Across these domains, learned surrogates evaluate candidate structures orders of magnitude faster than density functional theory (DFT), whether relaxing hypothetical inorganic crystals with universal interatomic potentials~\cite{deng2023chgnet}, predicting adsorbate--surface energetics with geometric representations such as CliffordIP~\cite{polat2026cliffordip}, or identifying electronic descriptors of hydrogen binding on doped oxides~\cite{kurban2026adsorption}. Yet rapid scoring does not guarantee verified discovery: near a crystal convex hull, millielectronvolt energy errors can invert stability assignments~\cite{bartel2020critical}, internal uncertainty estimates often miscalibrate under shift~\cite{tran2020uq}, and independent assessments of prominent crystal predictions underscore why unverified shortlists require first-principles auditing~\cite{cheetham2024gnome}.

Existing selection rules force discovery campaigns into a tension between error validity and discovery yield~\cite{truchon2007early}. Conformal selection~\cite{jin2023selection} guarantees finite-sample false discovery rate (FDR) control when historical calibration data are exchangeable with new candidates, supporting virtual compound screening~\cite{bai2025screening} and score optimization~\cite{bai2024optimized}. However, iterative materials exploration deliberately enters unseen elemental substitutions~\cite{wang2021wbm} and crosses repositories built under differing reference conventions~\cite{kirklin2015oqmd,wang2021mp2020}, violating exchangeability, while weighted conformal selection repairs shift only when the true likelihood ratio is known~\cite{jin2023weighted}. Sampling calibration labels directly from the target pool via known inclusion probabilities restores assumption-free validity on finite populations~\cite{horvitz1952sampling,wieczorek2023design}, as recently explored using uniform random slices of crystal candidates in CrystalJev~\cite{kang2026crystaljev}. Nevertheless, auditing an entire pool dilutes scarce DFT queries across low-yield tails, whereas restricting verification to top ranks concentrates informative labels at the risk of excluding deeper discoveries whenever a fixed cutoff or historical prior misjudges the target pool~\cite{tomarchio2026budget}.

Even when statistical sampling is valid, atomistic campaigns confront physical failure modes that domain-agnostic wrappers ignore, because inorganic stability is defined relative to competing phases on a composition--energy hull~\cite{jain2013mp}. Relaxing new polymorphs or decomposition products can displace candidates that initially appeared stable, while transferring predictors across repositories~\cite{schmidt2023alexandria} introduces systematic elemental energy offsets~\cite{stevanovic2012fere}. Moreover, when zero-cost surrogates rank an out-of-distribution pool poorly, an intermediate level of theory may be needed to bring genuine hits into a certifiable window~\cite{kandasamy2017multifidelity}. To resolve both statistical shift and moving physical targets within one verification budget, we introduce \method{} (audit-calibrated conformal selection) and make five contributions:
\begin{enumerate}
\interlinepenalty=10000
\item We formulate candidate selection on a finite pool as a two-stage experimental design combining adaptive window selection with randomized conformal calibration. Conditioning on any sequentially stopped and permanently removed pilot subset preserves exact error guarantees on the remaining candidates, even when positively labelled audit examples reweight an ensemble ranking.
\item We derive a closed-form shortlist approximation identifying when optimal screen depth grows linearly with the audit budget. In inorganic crystal discovery, we prove that relaxing subsystem-complete competitors eliminates post-audit convex-hull drift, reducing final-hull error from $46.4\%$ on a static hull to $9.5\%$.
\item We pair audit-calibrated selection with zero-label elemental energy alignment and a post-pilot diagnostic that invokes cheaper intermediate calculations only when single-fidelity yield would stall. Both domain closures maintain target-assay error validity regardless of bias in the initial surrogate or intermediate approximation.
\item We assemble \texttt{AuditMatML-Bench}, covering 1.27 million candidate entries across 92 validation and test pools in crystals, catalysis, metal--organic frameworks, drug-like molecules and proteins, with 26 crystal predictors among the models tested. Evaluating ten competing procedures under shared rankings and budgets isolates selection design from predictor accuracy and reveals reversals between average error and certified yield.
\item We execute a preregistered four-arm Quantum ESPRESSO (QE)~\cite{giannozzi2017qe} campaign on 484 published crystal structures at equal 50-query budgets. Follow-up relaxations confirmed 335 additional stable crystals for \method{} against 21 for the preregistered historical-prior comparator, with the audit consuming $17\%$ of total audit-and-verification compute.
\end{enumerate}

\begin{figure}[!htb]
\centering
\includegraphics[width=\textwidth]{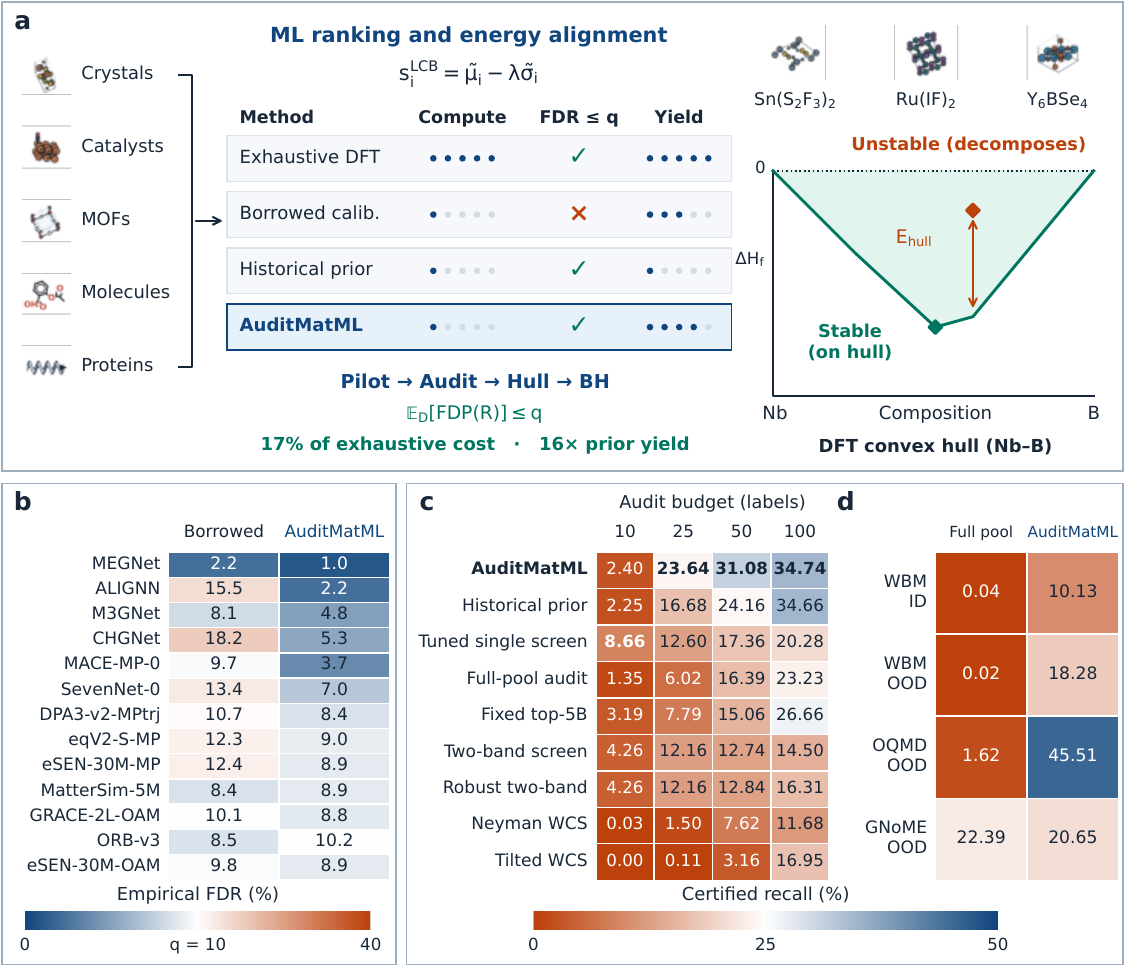}
\caption{Adaptive screening combines target-pool calibration with efficient discovery. \textbf{a}, Overview of \method{} across crystals, catalysts, metal--organic frameworks (MOFs), molecules and proteins. An excluded pilot guides screening before a uniform target-pool audit and Benjamini--Hochberg selection; energy alignment and subsystem hull closure support crystal stability assessment. In the GNoME campaign, the audit accounted for $17\%$ of total exhaustive compute, with $16\times$ the confirmed yield of historical-prior screening. Right: confirmed crystals $\mathrm{Sn(S_2F_3)_2}$, $\mathrm{Ru(IF)_2}$ and $\mathrm{Y_6BSe_4}$, and an Nb--B convex hull illustrating stable (on-hull) and unstable (above-hull) phases. \textbf{b}, Empirical FDR on WBM steps 4--5 using calibration from steps 1--2 or a 300-label target audit (100 draws, models ordered by F1). \textbf{c}, Mean certified recall at four audit budgets for \method{} and eight other FDR-controlling procedures at $q=10\%$, equally weighted across four held-out crystal pools. Recall is the percentage of all stable crystals in a pool on the unaudited shortlist; bold values mark the highest mean at each budget. \textbf{d}, Certified recall by pool with 25 labels, averaged over 400 paired draws. ID and OOD denote in-distribution and out-of-distribution test pools.}
\label{fig:overview}
\end{figure}

\section*{Results}

\subsection*{Target-pool adaptive screening resolves calibration shift and audit dilution}

To motivate \method{}'s two-stage design, we first ask whether a discovery campaign can reuse calibration thresholds from earlier rounds or simply audit a uniform slice of a new candidate pool. \method{} combines an optional screen-selection pilot with a uniform target-pool audit, using conformal p-values and the Benjamini--Hochberg (BH) step-up rule~\cite{benjamini1995controlling} to certify an unaudited shortlist at target level $q$, across atomistic and biomolecular pools, illustrated with verified GNoME crystal discoveries~\cite{merchant2023gnome} (Fig.~\ref{fig:overview}a). Without a fresh audit of the target pool, calibration carried forward from one discovery round frequently admitted excess false discoveries in the next. WBM contains candidate crystals generated through successive elemental substitutions~\cite{wang2021wbm}, providing a test of screening as discovery moves into new chemical compositions. When we calibrated predictions for later WBM crystal substitutions (steps 4--5) using labels from early substitutions (steps 1--2) at a nominal $10\%$ FDR target, seven of the thirteen interatomic potentials exceeded the target, six by more than two Monte Carlo standard errors, including models that ranked highly on Matbench Discovery~\cite{riebesell2025matbench}. Across repositories, transferring CHGNet calibration from WBM to the uncorrected Alexandria energy scale produced an empirical FDR of $64.5\%$, and even after elemental alignment, calibration borrowed from OQMD left almost nothing to certify in WBM or Alexandria. Similar breakdowns occurred when calibration moved from inexpensive catalyst slabs to larger slabs, or from one human protein to another using ESM-2 scores~\cite{lin2023esm2} in ProteinGym~\cite{notin2023proteingym}. By contrast, drawing 300 audit labels directly from the later WBM rounds capped empirical FDR at $10.2\%$ across all thirteen potentials (Fig.~\ref{fig:overview}b), and target-pool audits held empirical FDR at or below $10.7\%$ (calmodulin, within one standard error) across all nine repository and assay transfers. Supplementary Note 1 proves why sampling from the fixed target pool controls expected error without modeling the shift and establishes the minimum shortlist-size floor under weighted designs.

While sampling from the target pool restores error control, how those labels are distributed across ranks determines whether a small budget certifies a meaningful shortlist. Across four held-out crystal pools with 25 target labels per pool, \method{} placed $23.64\%$ of all stable crystals onto its unaudited shortlist, compared with $6.02\%$ for a full-pool audit, and matching the $23.23\%$ recall that a full-pool audit required 100 labels to reach (Fig.~\ref{fig:overview}c). Among the nine valid procedures tested, \method{} achieved the highest mean recall at 25, 50 and 100 labels, whereas the tuned single screen led only at 10 labels ($8.66\%$). Unequal-weight Neyman and boundary-tilted designs recovered fewer hits because small inclusion probabilities increase importance weights and the minimum certifiable shortlist size. At 25 labels, adapting a uniform screen yielded $45.51\%$ recall versus $1.62\%$ for a full-pool audit on OQMD, outperformed on both WBM splits, and preserved $20.65\%$ versus $22.39\%$ on hit-dense GNoME (Fig.~\ref{fig:overview}d); on WBM at 50 labels across seven shared rankings, \method{} shortlisted 485.0 stable crystals out of distribution and 93.8 in distribution versus 10.7 and 1.0 for CrystalJev's random-slice conformal rule (45-fold and 94-fold gains). Together, these crystal experiments establish that reliable sample efficiency requires pairing target-pool calibration with an adaptively truncated uniform screen, motivating a systematic evaluation across broader chemical and biological domains.

\subsection*{Benchmarking across 1.27 million entries exposes reversals between prediction error and discovery yield}

Extending beyond inorganic crystals, we asked whether one training-locked \method{} protocol maximizes certified recall without excess false discoveries across atomistic and biomolecular tasks, and whether predictors with lower average error always yield larger certified shortlists. To answer both questions, we constructed \texttt{AuditMatML-Bench}, comprising 1,267,849 candidate entries across 92 validation and test pools spanning WBM, OQMD and GNoME crystal stability (26 predictors, including 16 MPtrj-Strict models and nine open foundation potentials), adsorption configurations on catalyst surfaces from OC20-Dense~\cite{lan2023adsorbml}, band-gap screening of metal--organic frameworks from QMOF~\cite{rosen2021qmof,rosen2022qmof} and electronic-property screening of drug-like molecules from QMugs~\cite{isert2022qmugs}, alongside extension suites on compounds evaluated through MF-PCBA confirmatory biological-activity assays~\cite{buterez2023mfpcba} and ProteinGym protein variants with experimentally measured functional effects. OQMD and Alexandria provide DFT-based crystal structures and energies~\cite{kirklin2015oqmd,schmidt2023alexandria}, allowing us to test transfer across repositories with different energy-reference conventions. Related chemical systems, substrates, topologies and molecular scaffolds were held together so test splits measured genuine group transfer, and on the 31 core validation and test pools we evaluated \method{} against five design-valid alternatives and five unguaranteed heuristics (borrowed calibration, greedy top-$B$, plug-in probabilities, empirical Bayes local FDR~\cite{efron2008microarrays} and active upper-confidence-bound sampling) under both original and matched lower-confidence-bound (LCB) rankings.

\begin{figure}[t!]
\centering
\includegraphics[width=\textwidth]{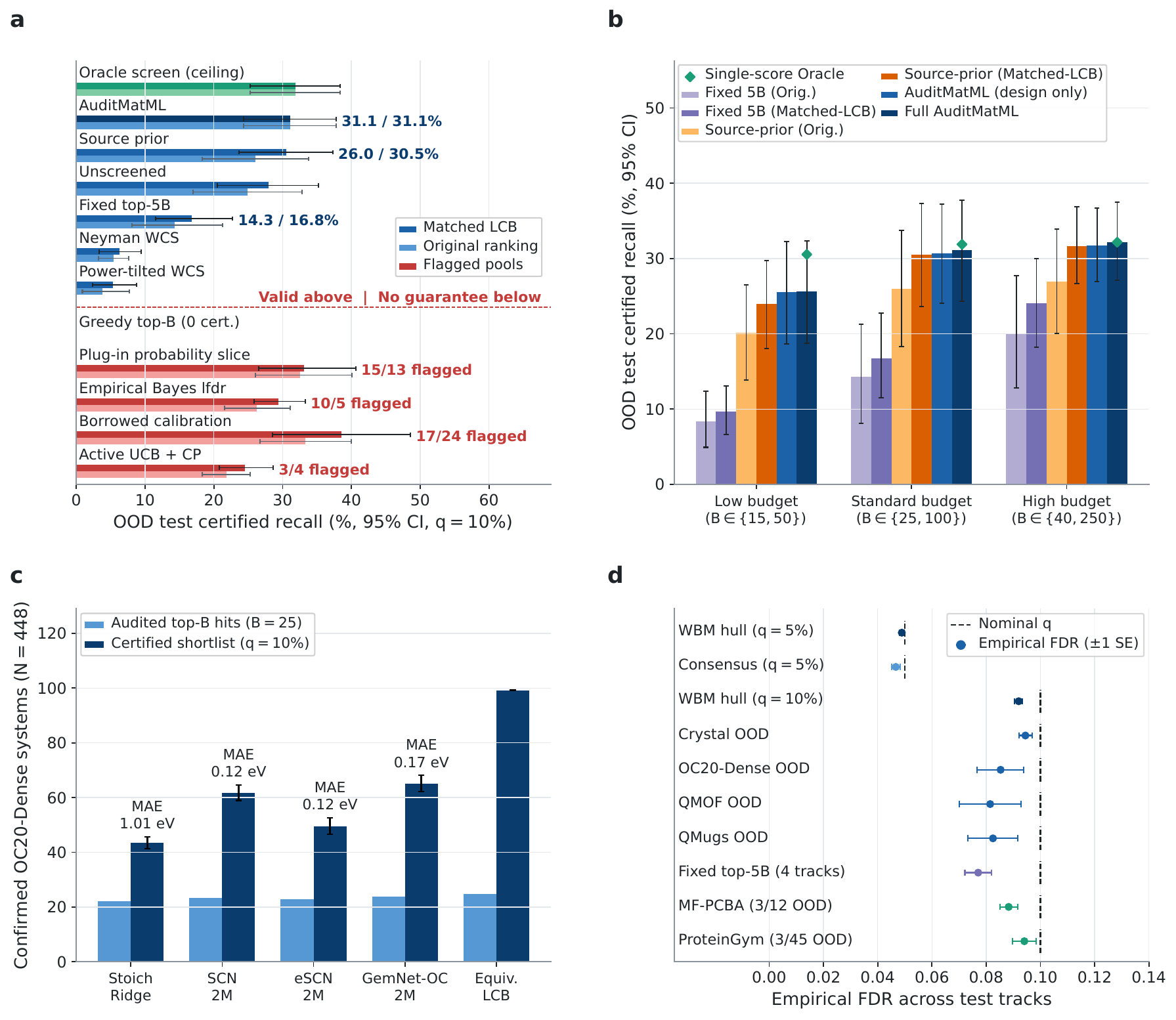}
\caption{Adaptive screening achieves the highest mean certified recall among FDR-controlling procedures under both ranking schemes. \textbf{a}, Certified recall on nine held-out out-of-distribution (OOD) pools under original and matched lower-confidence-bound (LCB) rankings. Counts mark pools flagged for excess FDR among all 31 validation and test pools. \textbf{b}, Recall at low, standard and high budgets using paired draws. Diamonds mark the single-score oracle screen ceiling. In \textbf{a,b}, intervals are $95\%$ stratified bootstrap intervals. \textbf{c}, Audited and shortlisted hits on unseen OC20-Dense adsorbates under a common fixed-window rule ($B=25$), with each predictor's mean absolute error. \textbf{d}, Empirical FDR on WBM, the four core tracks and the two extension suites. Dashed lines mark nominal targets. Error bars show one standard error.}
\label{fig:crossdomain}
\end{figure}

Across the nine held-out out-of-distribution (OOD) core pools at the standard budget, \method{} achieved the highest mean certified recall among FDR-controlling procedures at $31.1\%$, gaining $5.1$ percentage points over historical-prior screening and $16.8$ points over a fixed top-$5B$ window under original rankings, and retaining gains of $0.62$ points (positive on seven of nine pools; pool-level $p=0.207$, paired-draw $p=0.030$) and $14.4$ points when every procedure shared the same LCB ranking and historical prior (Fig.~\ref{fig:crossdomain}a). Across paired budgets, \method{} recovered $97.7\%$ of the empirical single-score oracle screen ceiling at the standard budget and $100.0\%$ at the high budget (Fig.~\ref{fig:crossdomain}b). Component ablations attributed the largest gain to adaptive screen selection, with further gains from ensemble ranking and in-screen refinement. Holding the conformal screening window fixed while varying the underlying predictor revealed that lower pool-wide prediction error did not guarantee higher discovery yield: on unseen OC20-Dense adsorbates, eSCN achieved lower mean absolute error (MAE, $0.12\;\text{eV}$) than GemNet-OC ($0.17\;\text{eV}$) yet placed fewer confirmed systems onto the certified shortlist, while the disagreement-penalizing equivariant LCB ensemble surpassed every individual model (Fig.~\ref{fig:crossdomain}c). The same reversal appeared on QMugs molecular band gaps, where Morgan random forests produced more shortlist hits than gradient boosting despite higher MAE, whereas on wide-gap frameworks PBE-D3BJ enabled 100 audit labels to certify all 400 unaudited candidates in the screen with $100\%$ precision (Table~\ref{tab:crossdomain}).

\begin{table}[t!]
\caption{Predictor accuracy and discovery yield under the same screening rule. Each draw audits $B=100$ of the top $5B$ candidates at a $10\%$ FDR target. Counts average hits in the audit and in the unaudited shortlist over 200 draws. Mean absolute error (MAE) uses the units shown for each task. The dash marks a ranking-only ensemble. ID and OOD denote in-distribution and out-of-distribution test pools.}
\label{tab:crossdomain}
\centering
\fontsize{9bp}{11bp}\selectfont
\setlength{\tabcolsep}{3pt}
\begin{tabular*}{\linewidth}{@{\extracolsep{\fill}}lrrr@{}}
\toprule
Predictor & MAE & Audited hits & Shortlist hits \\
\midrule
\multicolumn{4}{l}{\itshape Crystal stability, OQMD (OOD, eV/atom)} \\
CHGNet & 0.118 & 86.2 & 191.3 \\
ORB-MPtrj (bridged) & 0.074 & 94.0 & 373.6 \\
Bridged LCB ensemble & --- & 92.2 & 349.9 \\
\addlinespace
\multicolumn{4}{l}{\itshape Framework band gap, QMOF (HSE06 gap $\ge 4.0$~eV, OOD, eV)} \\
PMTransformer & 0.795 & 58.7 & 7.9 \\
MOFTransformer & 0.765 & 63.6 & 8.4 \\
Geometry MLP & 0.716 & 70.4 & 36.3 \\
PBE-D3BJ (DFT surrogate) & 0.581 & 100.0 & 400.0 \\
\addlinespace
\multicolumn{4}{l}{\itshape Molecular band gap, QMugs (DFT gap $\le 7.0$~eV, ID, eV)} \\
RDKit 2D ridge & 0.478 & 16.0 & 0.2 \\
Morgan random forest & 0.384 & 90.4 & 325.0 \\
Morgan gradient boosting & 0.344 & 86.6 & 207.3 \\
xTB $\Delta$-gradient boosting & 0.216 & 97.8 & 391.2 \\
\bottomrule
\end{tabular*}
\end{table}

Crucially, none of the design-based conformal procedures crossed the excess-FDR flag threshold in any of the 31 core validation and test pools at any budget tier, whereas borrowed calibration, empirical Bayes thresholding, plug-in probability slices and active sampling repeatedly violated error control, and \method{} likewise achieved the highest flag-free held-out recall on MF-PCBA ($40.5\%$) and ProteinGym ($47.5\%$) (Fig.~\ref{fig:crossdomain}d). Moreover, \method{}'s advantage widened at stricter error tolerances across seven held-out pools tested at three targets, gaining $7.1$ points over historical-prior screening at $q=5\%$ (certifying $4.4$ times the recall of an unscreened audit) with zero flagged pools, as detailed alongside the full benchmark breakdowns in Supplementary Note 2 (Supplementary Tables S2--S6). Because conformal stopping is dictated by false positives intruding near the top of the queue rather than average error across mediocre candidates, maximizing certified materials discovery requires understanding both how screen depth scales with budget and how competing phases define those top-tail labels.

\subsection*{Linear screen scaling and subsystem-complete closures prevent convex-hull drift}

\begin{figure}[t!]
\centering
\includegraphics[width=\textwidth]{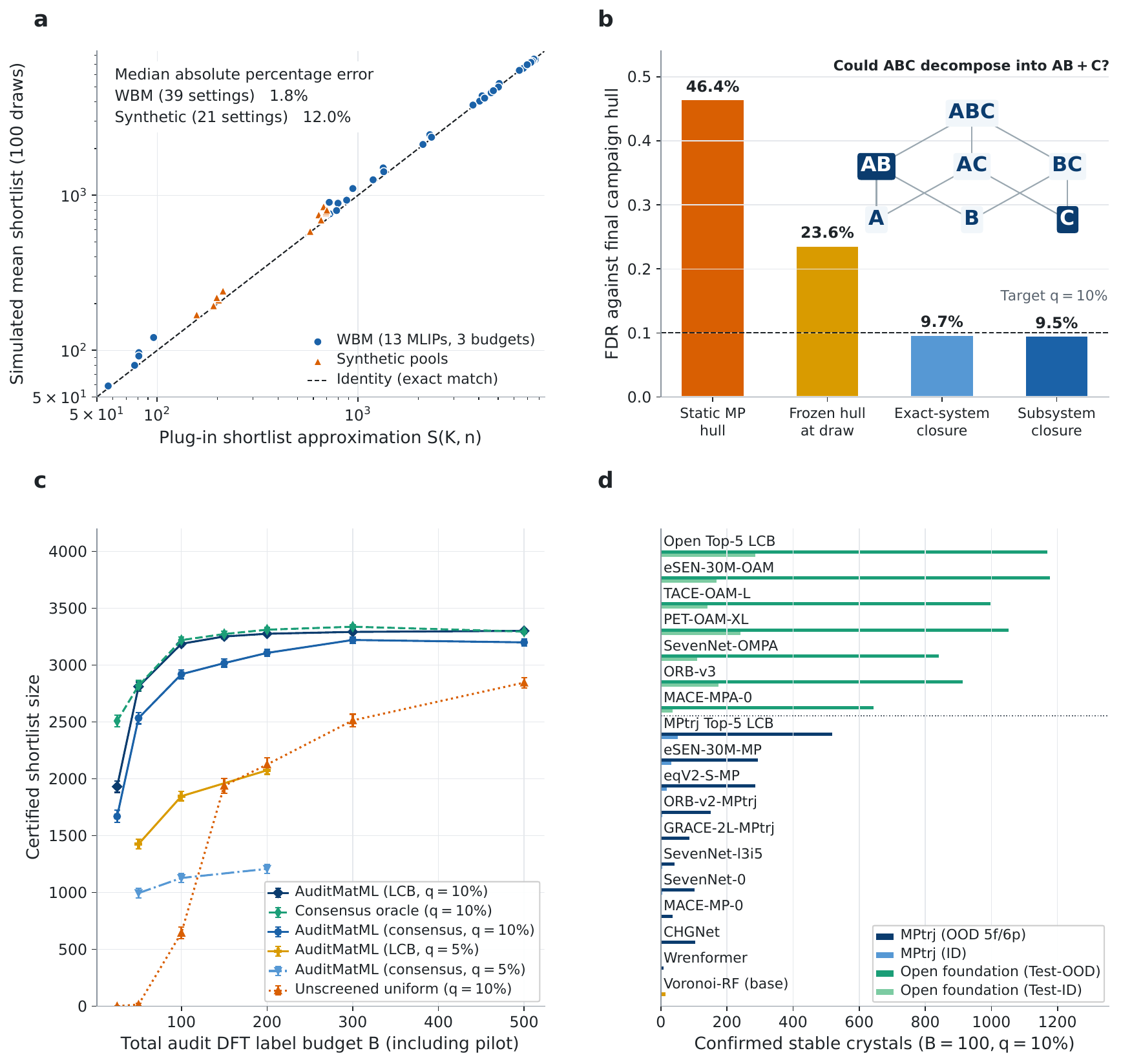}
\caption{Subsystem-complete verification reduces FDR against the final hull from 46.4\% to 9.5\%. \textbf{a}, Predicted shortlist size versus Monte Carlo estimates across WBM model--budget combinations and synthetic pools. Percentage errors are relative to the simulated mean and include all 60 settings. Eight zero predictions fall outside the log axes. \textbf{b}, Error against the final merged WBM and Materials Project hull as the set of relaxed competitors changes (five-model consensus, $B=200$). The tree shows the chemical subsystems of ABC. Subsystem closure tests, for example, whether a mixture of AB and C (highlighted) has lower energy than ABC. \textbf{c}, Certified shortlist size across audit budgets on held-out-filtered WBM ($N=47{,}339$ after removing the chemical systems reserved for QE evaluation), comparing LCB and median ensemble scores, unscreened audits and an oracle screen ($q=5\%$ or $10\%$, 1,000 draws, one standard error). \textbf{d}, Confirmed shortlist crystals for representative potentials on whole-cluster in-distribution and OOD splits ($B=100$, $q=10\%$, 200 draws).}
\label{fig:crystals}
\end{figure}

Focusing on inorganic crystal stability, we next asked how optimal screen depth scales with the verification budget and which competing phases must be relaxed during auditing so that certified labels remain valid against the final campaign hull. Widening the screen captures deeper true hits but increases the conformal p-value penalty per audited label; our closed-form plug-in approximation predicts shortlist yield accurately for the strongest predictors across 60 WBM model--budget settings and synthetic pools (Fig.~\ref{fig:crystals}a) and implies that optimal screen depth grows linearly with audit budget. Yet statistical screen optimization alone cannot protect crystal shortlists if the thermodynamic reference hull shifts after selection. A ternary candidate $\mathrm{ABC}$ that appears stable against the initial Materials Project hull can be displaced above the hull once unrelaxed polymorphs or subsystem competitors such as $\mathrm{AB} + \mathrm{C}$ in the pool are relaxed; relaxing every candidate across all constituent chemical subsystems guarantees exact agreement between audit labels and the final merged hull, cutting final-hull FDR on WBM ($B=200$, $q=10\%$) from $46.4\%$ on a static hull to $9.5\%$ under subsystem-complete closure (Fig.~\ref{fig:crystals}b). Supplementary Note 3 confirms exact audit-to-final-hull agreement across 48,772 WBM steps 4--5 crystals (Supplementary Table S7) and evaluates standalone functional-property compute savings (Supplementary Fig. S1).

Within this physically closed protocol, ranking quality near the head of the list strongly governed shortlist size. Penalizing inter-potential disagreement via the zero-label LCB score demoted isolated, overly optimistic energy predictions, producing larger certified shortlists than both median consensus and cross-pool supervised logistic regression across every crystal repository and budget tested and closely tracking the consensus oracle screen on held-out-filtered WBM ($N=47{,}339$, Fig.~\ref{fig:crystals}c). Across whole-cluster in-distribution and $5f$/$6p$ OOD splits at $B=100$, concentrating the audit inside an adaptive screen consistently amplified confirmed crystal yield from strict MPtrj models up to open foundation potentials and their five-model LCB ensemble (Fig.~\ref{fig:crystals}d). Subsystem-complete closure and disagreement-penalized ensembles thus secure crystal certification within a shared DFT convention, leaving the practical challenge of bridging incompatible repository energy scales and rescuing campaigns where fast surrogates carry weak top-tail signal.

\subsection*{Reference-phase energy bridges and pilot-triggered assays rescue mismatched and low-signal pools}

\begin{figure}[t!]
\centering
\includegraphics[width=\textwidth]{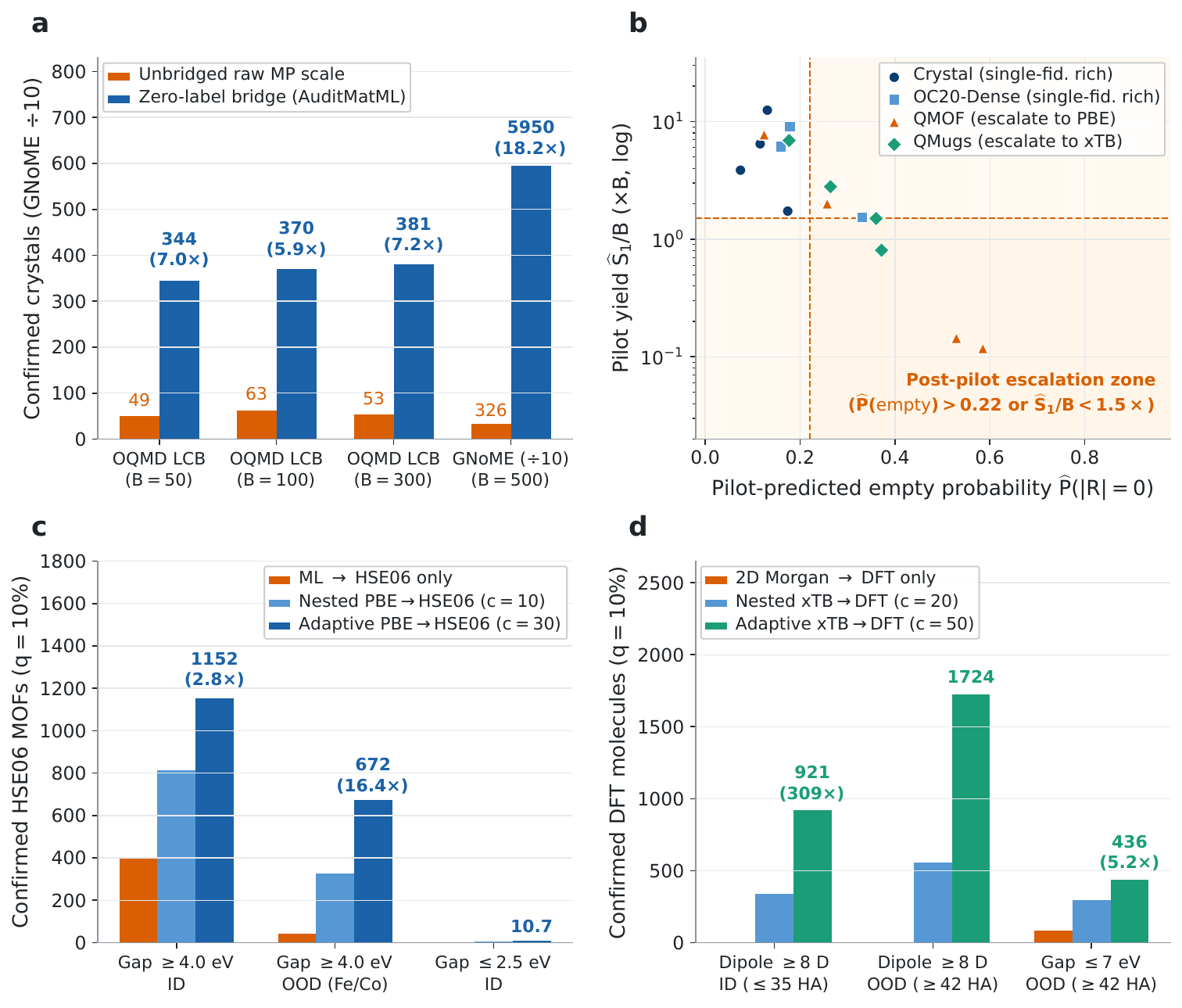}
\caption{Energy alignment and assay escalation recover more confirmed candidates at fixed budgets. \textbf{a}, Confirmed crystals on OQMD and GNoME with and without a reference-based energy correction. GNoME counts are divided by ten. \textbf{b}, Pilot estimates of the probability of an empty shortlist and expected shortlist size per unit budget across the 16 test pools. Lines show the thresholds selected on validation data. \textbf{c}, Frameworks confirmed after escalating from a learned ranking through PBE-D3BJ to HSE06. \textbf{d}, Molecules confirmed after refining a fingerprint ranking with GFN2-xTB before the target DFT audit. Both escalation benchmarks use 200 draws at $B=100$ expensive-equivalent queries and $q=10\%$.}
\label{fig:bridges}
\end{figure}

When a predictor is trained under one database's energy corrections or confronts an OOD pool where inexpensive descriptors rank hits poorly, how can a campaign recover discovery yield without sacrificing target-assay error control? On OQMD, interatomic potentials trained on Materials Project energies systematically misranked candidates against OQMD's native thermodynamic scale; fitting elemental energy offsets on shared reference compositions before the draw consumed zero target labels and increased confirmed crystals nearly sixfold at the standard budget ($5.9$-fold to $7.2$-fold across $B=50, 100, 300$). Applying reference-scale bridging to 24,872 GNoME candidates judged against the uncorrected Alexandria hull raised mean confirmed stable crystals at $B=500$ from 326 to 5,950 over 1,000 draws, an $18.2$-fold gain (Fig.~\ref{fig:bridges}a).

For held-out open-shell frameworks and large molecules ($\ge 42$ heavy atoms), the pilot itself acted as a zero-target-leakage reliability diagnostic by forecasting an elevated probability of an empty shortlist or low shortlist yield per unit budget (Fig.~\ref{fig:bridges}b). Whenever an intermediate calculation was available, crossing the validation-locked escalation threshold routed part of the shared budget to refine the ranking before locking the final target-assay screen: on wide-gap frameworks, this conditional rule invoked PBE-D3BJ on $61.5\%$ of draws, while two-assay escalation lifted OOD Fe/Co HSE06 confirmations $16.4$-fold from 41 to 672 (Fig.~\ref{fig:bridges}c), and refining fingerprint rankings with GFN2-xTB~\cite{bannwarth2019gfn2xtb} raised confirmed high-dipole DFT molecules $309$-fold in distribution (to 921) and from fewer than one to 1,724 on the OOD size stratum (Fig.~\ref{fig:bridges}d). Because conformal p-values used only expensive target labels, nested escalation preserved FDR control even though directly thresholding the biased intermediate assay violated the $10\%$ limit on both benchmarks; across functional and held-out pools, certified shortlists saved up to 240,128 net CPU-hours on dielectric screening, yielded 17 times as many stiff crystals on bulk modulus at 50 labels, and returned $4.3$ confirmed crystals on OQMD, $10.1$ to $10.9$ adsorption systems, $6.7$ frameworks and $17.2$ molecules per expensive query. Having validated statistical calibration, subsystem closure and reference alignment retrospectively, we combined all three in a preregistered prospective Quantum ESPRESSO campaign.

\subsection*{Preregistered Quantum ESPRESSO verification confirms 335 GNoME crystals after a 50-query audit}

\begin{figure}[t!]
\centering
\includegraphics[width=\textwidth]{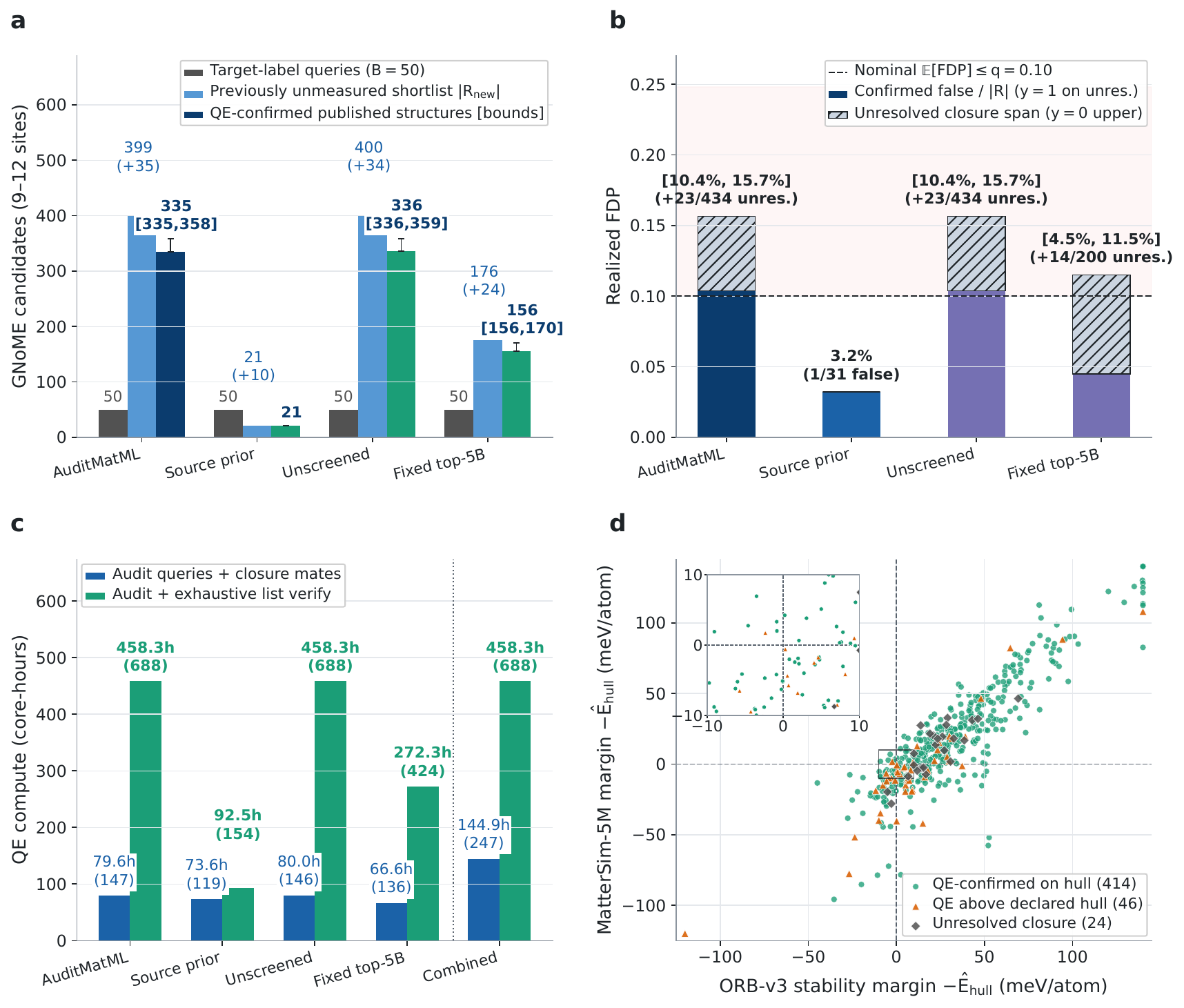}
\caption{A preregistered QE campaign confirmed 335 new stable crystals with adaptive screening versus 21 with historical-prior screening. \textbf{a}, Queries, candidates unmeasured at shortlist lock and subsequent confirmations per arm. Brackets bound the possible counts across unresolved subsystem calculations. \textbf{b}, Realized false discovery proportion (FDP) over the complete locked shortlist. Hatching spans the possible outcomes of unresolved cases. The dashed line marks the $10\%$ target for expected FDP. \textbf{c}, Measured core-hours for the audit alone and for the audit plus shortlist verification. The campaign totals count shared calculations once and exclude the separate near-hull rechecks. \textbf{d}, ORB-v3 and MatterSim-5M stability margins before the draw, colored by subsequent QE outcome against the declared hull.}
\label{fig:prospective}
\end{figure}

GNoME (Graph Networks for Materials Exploration) uses graph neural networks to identify candidate inorganic crystal structures. Its published predictions provide a setting for testing whether a limited first-principles audit can turn a large predicted candidate pool into a certified discovery shortlist. We asked how many previously unverified crystals a 50-query first-principles audit can certify prospectively when historical base rates severely underestimate the stability prevalence of a published foundation-model cohort. We fixed 4,606 Materials Project reference phases, elemental energy bridges and 204 cohort subsystem competitors before auditing a disjoint cohort of 484 published 9--12-site GNoME structures. All four preregistered arms started from the same ORB-v3~\cite{rhodes2025orbv3} and MatterSim-5M~\cite{yang2024mattersim} LCB ranking, received 50 target-label queries at $q=10\%$, and locked their shortlists prior to follow-up QE verification of all remaining candidates. Because only $5.8\%$ of crystals in the historical WBM training pool were stable compared with $90.0\%$ of resolved GNoME targets, historical-prior screening closed its window at 31 unaudited candidates and confirmed 21 stable crystals (versus 156 for fixed top-$5B$), whereas \method{}'s two-query pilot detected deep stability, kept all 434 unaudited candidates eligible, and confirmed 335 new stable crystals (matching full-pool auditing at 336; a 16-fold lead and preregistered gain of 314 over historical-prior screening that held across all possible outcomes of the six unresolved cases, Fig.~\ref{fig:prospective}a and Supplementary Table S1). The 315 crystals confirmed by \method{} but discarded by historical-prior truncation span binary through quinary compounds, including deeply stable phases such as $\mathrm{Ru(IF)_2}$ ($239\;\text{meV/atom}$ below the hull), $\mathrm{Sn(S_2F_3)_2}$ ($186\;\text{meV/atom}$ below the hull) and deep-ranked chalcohalides such as $\mathrm{Y_6BSe_4}$ at rank 196.

Exhaustive post-lock QE relaxations also confirmed the physical necessity of subsystem-complete hull closure in live discovery. Of the 46 crystals that QE placed above the declared hull, 20 decomposed into competing phases from within the prospective cohort itself rather than static reference entries, yielding a realized shortlist false discovery proportion between $10.4\%$ and $15.7\%$ across unresolved cases against the $10\%$ expectation target (Fig.~\ref{fig:prospective}b). Auditing and relaxing required subsystem mates consumed $79.65$ core-hours across 147 structures or $17\%$ of the $458.26$ core-hours across 688 structures for the audit and subsequent shortlist verification (Fig.~\ref{fig:prospective}c). Consistent with our ensemble design, pre-draw LCB margins were zero or negative for $70\%$ of crystals later placed above the hull versus $31\%$ of confirmed stable crystals (Fig.~\ref{fig:prospective}d). At tighter settings, 9 of 14 resolved near-hull rechecks retained the same classification (Supplementary Note 2). These prospective relaxations demonstrate that a modest, preregistered first-principles audit can adaptively certify hundreds of complex multinary crystals under the declared thermodynamic hull, with subsequent calculations verifying individual candidates.

\section*{Discussion}

By casting candidate selection on a finite pool as a two-stage adaptive experimental design coupled with pre-draw physical closures, \method{} converts existing surrogate predictions into statistically certified discovery shortlists without assuming exchangeability with historical databases. Across ten competing selection strategies and five discovery domains, allocating a small budget between an excluded screen-selection pilot and a fresh uniform audit consistently approached empirical oracle-screen recall while maintaining target-pool false discovery rate control.

Separating predictor quality from selection design in \texttt{AuditMatML-Bench} also clarifies how discovery surrogates should be evaluated and deployed. Standard regression metrics such as pool-wide mean absolute error weight the unpromising bulk of a library, whereas certified shortlist yield depends on whether false positives intrude into the highest ranks, explaining why predictors with higher average error outperformed lower-error alternatives on both catalyst adsorption and molecular band gaps and why disagreement-penalizing ensembles expanded shortlists across every crystal repository. At the campaign level, the ratio of certifiable candidates to the verification budget delineates three practical operating regimes: in large, sparse pools, adaptive screening concentrates queries where hits are dense enough to certify a nonempty list; in hit-rich cohorts such as our prospective GNoME trial, pilot probes detect deep stability and prevent historical priors from discarding hundreds of valid multinary compounds; and in low-signal out-of-distribution spaces, the post-pilot empty-list diagnostic triggers an intermediate quantum approximation before committing target-fidelity compute.

Because finite-pool conformal selection controls the false discovery proportion in expectation across randomized audit draws, any single realized shortlist can fluctuate modestly around the nominal target, as observed in our single-seed prospective campaign. In addition, our first-principles confirmations establish zero-Kelvin thermodynamic stability against the declared reference and cohort subsystem phases under the chosen functional; finite-temperature vibrational free energies, kinetic decomposition barriers and laboratory synthesizability remain distinct experimental questions.

Future methodological work could derive exact closed-form distributions for the randomized Benjamini--Hochberg stopping rank, eliminating the need for Monte Carlo shortlist simulations during pilot screen selection. Extending adaptive pilot-and-audit allocation with dynamic e-value wealth across multi-round generative crystal loops and autonomous synthesis platforms offers a direct path toward closed-loop discovery campaigns with continuous, assumption-free error guarantees.

\section*{Methods}

\subsection*{Screen selection, audit and error control}

Given $N$ ranked candidates, a budget of $B$ target measurements and a target FDR $q$, Algorithm~\ref{alg:audit} returns a shortlist of unaudited candidates while sharing a single measurement budget between the optional pilot and the main audit.

\begin{algorithm}[htbp]
\caption{Audit-calibrated selection at a single target fidelity}\label{alg:audit}
\smallskip\hrule\smallskip
\begin{algorithmic}
\Require Ranked pool of $N$ candidates, budget $0<B<N$ and target FDR $q$
\Ensure Shortlist of candidates whose target labels were unmeasured at selection
\State Fix the initial scores and target definition. Set the pilot $P=\varnothing$.
\If{$(B+1)q<2$}
  \State Probe successive outer rank bands to choose the screen depth.
\ElsIf{$N\leq6.5B$}
  \State Keep the full pool without a pilot.
\Else
  \State Probe ranks across the pool, starting in the tail.
  \State Keep the pool if tail hits suffice; otherwise choose depth by simulated yield.
\EndIf
\State Set aside all pilot candidates $P$ and lock the remaining screen $S$.
\State Draw $B-|P|$ candidates uniformly without replacement from $S$ and measure their labels.
\If{multiple scores and sufficient examples are available}
  \State Refit the ranking using audited positives and the pooled remainder of $S$.
\EndIf
\State Compute randomized conformal p-values for the unaudited candidates.
\State \Return the candidates selected by Benjamini--Hochberg at level $q$.
\end{algorithmic}
\smallskip\hrule
\end{algorithm}

After locking the screen, let $D$ indicate which candidates were drawn, writing $C$ for the audited set and $T$ for the remaining $m$ unaudited candidates in the screen. A candidate with score $s_i$ is a hit if $y_i=1$ and a miss if $y_i=0$, while candidates outside the screen have $\pi_i=0$ and are ineligible for selection. Under a uniform audit, each candidate in $T$ is compared with the audited misses that scored at least as highly, and we apply the BH step-up rule to the resulting p-values.

\begin{proposition}[Randomized conformal p-values on a fixed pool]
\label{prop:randomised}
Inside an equal-weight uniform audit (Bernoulli or fixed-size $n$) of a fixed pool of $K$ candidates ordered by score, draw independent $U_j \sim \mathrm{Uniform}(0, 1)$ for $j \in T$ independent of $D$, and define
\begin{equation}
p_j^{\mathrm{rand}} = \frac{\sum_{i \in C} \one\{y_i = 0,\, s_i > s_j\} + U_j\big(1 + \sum_{i \in C} \one\{y_i = 0,\, s_i = s_j\}\big)}{|C| + 1}.
\label{eq:prand}
\end{equation}
Using the randomized p-values in Eq.~\eqref{eq:prand}, Benjamini--Hochberg at level $q$ on $\{p_j^{\mathrm{rand}}\}_{j \in T}$ satisfies $\E_{D, U}[\FDP] \le q$, and its certified set contains the deterministic conformal BH set on every realization.
\end{proposition}

The numerator in Eq.~\eqref{eq:prand} counts audited misses ranked above candidate $j$ and adds a randomized contribution for the candidate itself and any tied audited misses; the denominator is the audit size plus one. Smaller p-values indicate stronger evidence for selection. In Proposition~\ref{prop:randomised}, $\FDP(R)=\sum_{j\in R}(1-y_j)/\max(1,|R|)$ for shortlist $R$, and the expectation is taken over the random audit draw and tie breaking while holding the candidates, scores and physical labels fixed. Thus, the expected fraction of misses in the selected shortlist is at most $q$. The proof is given in Supplementary Note 1.

The pilot can adapt the screening strategy because its candidates are excluded before a fresh certification audit of the remaining pool. The following result states how this separation preserves error control.

\begin{corollary}[Design-before-draw invariance after an adaptive or sequentially stopped pilot]
\label{cor:pilot}
Suppose any pilot subset $P_\tau \subset [N]$ is selected and labelled by an arbitrary adaptive or sequentially stopped rule (with stopping time $\tau$ measurable with respect to observed pilot labels), removed permanently from the pool ($[N] \setminus P_\tau$), and used to fit candidate scores, energy bridges, target levels $q_\tau$, or inclusion probabilities $\pi$ on $[N] \setminus P_\tau$. If the pilot selects level $q_\tau$, fixed-pool control on the remaining candidates gives
\[
\E[\FDP\mid P_\tau,y_{P_\tau}]\le q_\tau,\qquad \FDR\le\E[q_\tau].
\]
 A fixed level $q$, or a pilot-selected level bounded by $q$, guarantees $\FDR\le q$ unconditionally.
\end{corollary}

\paragraph{Audit weights.}
Under Corollary~\ref{cor:pilot}, unequal-weight comparisons assign design weights $w_i=(1-\pi_i)/\pi_i$ prior to the main draw, representing test-to-audit odds for independent Bernoulli sampling and specifying the fixed-size rejective law for sampling without replacement. 

\paragraph{Weighted p-values.}
Setting $\hat V_j=-s_j$ for an unaudited candidate and $V_i=M y_i-s_i$ in the audit with $M=2\max_i|s_i|+1$ gives the deterministic weighted p-value
\[
p_j=\frac{\sum_{i\in C}w_i\one\{V_i\le\hat V_j\}+w_j}{\sum_{i\in C}w_i+w_j}.
\]

\paragraph{Weighted selection.}
For unequal weights, we compute the auxiliary BH rejection size $k_j$ with $p_j$ set to zero and candidate $j$ included in the comparison for other candidates, retain $p_j\le qk_j/m$, and select those with $k_j\le r$ for the largest $r$ such that at least $r$ retained candidates satisfy this inequality (returning an empty list if no such $r$ exists).

\subsection*{Crystal stability and energy alignment}

For inorganic crystals, write $\mathcal S(i)$ for the element set of candidate $i$, fix the reference phases $A$ before the draw, and count a hit when energy above the hull is at most $10^{-6}\;\mathrm{eV/atom}$. Initial reference phases come from the Materials Project or the repository under study, and later rounds incorporate all structures relaxed in earlier rounds. Relaxing every pool candidate sharing the exact element set fixes the label relative to same-system polymorphs, whereas relaxing all constituent subsystems recovers the exact final-campaign label.

A crystal can decompose only into phases containing its constituent elements. Evaluating all such competitors in the campaign therefore fixes its stability against the final campaign hull.

\begin{corollary}[Subsystem-complete convex-hull closure eliminates final-hull drift]
\label{cor:subsystem}
Define the subsystem closure $\mathrm{cl}(i) = \{k \in [N] : \mathcal{S}(k) \subseteq \mathcal{S}(i)\}$. Because the thermodynamic convex hull over element set $\mathcal{S}(i)$ depends exclusively on phases whose constituent elements lie inside $\mathcal{S}(i)$, for every $i \in [N]$,
\[
\Delta E_{\mathrm{hull}}(i \mid A \cup \mathrm{cl}(i)) = \Delta E_{\mathrm{hull}}(i \mid A \cup [N]).
\]
 Relaxing all members of $\mathrm{cl}(i)$ whenever $i$ is audited therefore guarantees exact finite-sample $\E_D[\FDP] \le q$ directly against the final merged campaign hull $A \cup [N]$.
\end{corollary}

Using the competitor closure in Corollary~\ref{cor:subsystem}, we evaluate each audited crystal against all thermodynamically relevant phases, and before the audit we rank candidates using pymatgen phase diagrams~\cite{ong2013pymatgen} built from measured reference phases and predicted candidate energies (using the decomposition margin against other phases for predicted hull members).

To align formation energies across two reference scales sharing measured phases, let $r_i=E_i^{\rm t}-E_i^{\rm b}$ and $c_i$ denote the composition vector, and fit the elemental correction $c_i^\top\beta$ to $r_i$ by ridge regression ($\lambda=10$). We exclude residuals at least $0.30\;\mathrm{eV/atom}$ from the median in the initial fit, retain phases within $0.10\;\mathrm{eV/atom}$ of the previous prediction across two refits, and add the final offset before constructing the hull. For QE calculations, we apply MP2020 anion and oxide corrections prior to fitting; for GNoME candidates evaluated on an uncorrected PBE hull, we subtract the stoichiometric MP2020 correction from the reported energy to obtain $\hat e_{\rm bridged}$ and rank by $-(\hat e_{\rm bridged}+|\hat e_{\rm bridged}-\hat e_{\rm MP\text{-}OQMD}|)$, where the second estimate comes from the MP--OQMD comparison. When shared phases and compatibility corrections are unavailable, elemental offsets are fitted on the excluded pilot via leave-one-out cross-validation.

\subsection*{Prospective crystal verification}

We constructed the prospective cohort from published GNoME structures after excluding all 1,101 previously exposed development structures. Because no eligible structure with at most eight sites remained, we used the prespecified stratum of nine to twelve sites, excluding prior benchmark structures and any target whose competing phases overlapped historical or development structures or compositions. This yielded 484 selectable targets, 204 additional subsystem competitors and 4,606 frozen public Materials Project reference phases fixed before any prospective calculation.

All four prospective arms started from the same ORB-v3 and MatterSim-5M ranking with 50 target-label queries per arm at $q=0.10$, registering the cohort, ranking, random seed, procedures, retry rules and verification plan prior to the first query. Historical-prior screening used a prior estimated from 3,925 WBM training crystals, while secondary comparators drew 50 audit labels from either the full pool or the top $5B$ candidates. Each arm observed only its own query outcomes and locked its shortlist before follow-up verification; the primary endpoint was the difference in newly shortlisted QE-confirmed hits between \method{} and historical-prior screening, counting shared relaxations once in campaign compute and bounding unresolved outcomes across both possible labels.

Structures were prepared with the Atomic Simulation Environment~\cite{larsen2017ase} and relaxed (atomic positions and cell vectors) in QE 7.5 using GBRV PBE ultrasoft pseudopotentials~\cite{garrity2014gbrv} at wavefunction and charge-density cutoffs of 40 and 200 Ry, $0.3\;\text{\AA}^{-1}$ $k$-point spacing and $0.01$ Ry cold smearing, with a prespecified restart from the intermediate geometry if the initial run did not converge. Up to 16 targets nearest the hull were rechecked at cutoffs of 60 and 300 Ry and $0.2\;\text{\AA}^{-1}$ spacing.

\subsection*{Ranking candidates and choosing screen depth}

Before the pilot, we orient all $M$ predictor scores so larger values favour discovery, using stability margins for crystal potentials and interquartile-range scaling on out-of-fold predictions for molecular and framework models. When $M\ge4$, each candidate's lowest score is raised to its second-lowest value, and candidates are ranked by the resulting mean minus $\lambda$ times the population standard deviation across predictors ($\lambda=1$ for crystals and $0.75$ for two-dimensional molecular or framework ensembles). Table~\ref{tab:pilotsettings} summarizes the pilot probing and stopping settings.

\begin{table}[!htb]
\caption{Settings for the pilot branches of the two-stage selection algorithm.}
\label{tab:pilotsettings}
\small
\begin{tabular}{@{}>{\raggedright\arraybackslash}p{.23\linewidth}>{\raggedright\arraybackslash}p{.71\linewidth}@{}}
\toprule
Pilot decision & Setting \\
\midrule
Outer-band probes & At most $\min(4,\max(2,\lfloor B/4\rfloor))$, one per band. A probe that misses reduces depth to $\max(K_{\min},\operatorname{round}(0.68K))$, with $K_{\min}=\max(B+2,\operatorname{round}(1.35B))$. Start beyond rank $14B$ if $N>14B$. \\
Stratified probes & Target $18\%$ of $B$, capped at 25 labels. For $B\ge20$, protect the top $\min(\lfloor0.2B\rfloor,\lfloor N/10\rfloor)$ ranks. Probe up to four tail strata. If $N>30B$ and the pilot cap exceeds six, draw other probes from the top $25B$ ranks. \\
Tail decision & With four tail probes available and further pilot candidates, keep the full screen after $\lceil4(1-5q)\rceil$ hits, clipped to $[2,4]$. Use $\lceil4(1-q)\rceil$ with the same bounds if $(B-3)q<2$ or $N>25B$. Stop probing the tail when the threshold is reached or unreachable. \\
Early stopping & For a pilot cap of at least 11, check after $60\%$ of pilot labels (at least eight) and four labels later. Stop if the gain in shortlist size estimated from 100 simulations is at most $0.45$ times the sum of mean shortlist size per remaining label and $0.5$. \\
\bottomrule
\end{tabular}
\end{table}

For the stratified pilot, we model hit probability via logistic regression on the standardized clipped logit of fractional rank $u_i=(r_i-0.5)/N$ and standardized $u_i$ subject to nonpositive slopes, with quadratic penalties $\lambda(\beta-a)^2/2$ of $(0.04,0.06,0.60)$ centred at $(\operatorname{logit}[(S_P+0.5)/(|P|+1)],-1,0)$ for $S_P$ pilot hits. Using a Laplace approximation and 250 shared-draw simulations, we maximize mean yield after trimming the largest $10\%$ among depths achieving a nonempty shortlist in at least $15\%$ of simulations (falling back to the best untrimmed-eligible depth preferring wider screens on ties, or $\min(N_r,\max(n+1,2\max(\hat k,n)))$ when all simulated yields vanish, where $N_r$ is remaining pool size, $n$ is audit size and $\hat k$ is the deepest prefix with estimated null fraction at most $q$).

When refining a multi-model ranking inside the locked screen, audited misses and unaudited candidates are pooled symmetrically so exchangeability among null and test units holds, using rank-normalized predictor scores, the initial ranking, median prediction and negative interquartile range as features $x_k$. Setting $\tilde y_k=1$ for audited or excluded pilot hits and $\tilde y_k=0$ otherwise with class-balancing weights $\omega_k$, we fit nonnegative weights $w$ by minimizing
\begin{equation}\label{eq:contrast}
\sum_{k \in S \cup P_\tau} \omega_k \Big[\log\big(1 + e^{\beta_0 + x_k^\top w}\big) - \tilde{y}_k(\beta_0 + x_k^\top w)\Big] + \frac{1}{4}(\beta_0 - 0.75)^2 + \frac{\lambda_2}{2}\|w - e_0\|_2^2 + \lambda_1 \sum_{m \ge 1} w_m,
\end{equation}
where $e_0$ assigns all weight to the initial ranking, $\lambda_2=6$ and $\lambda_1=0.55^2\sqrt{n_{\rm pos}}$ for $n_{\rm pos}$ positive examples. After minimizing Eq.~\eqref{eq:contrast}, we normalize the fitted weights to unit Euclidean norm and blend the learned score with the initial score using weight $\min(0.70,n_{\rm pos}/(n_{\rm pos}+16))$ when at least four excluded pilot labels span both classes and $\min(0.65,n_{\rm pos}/(n_{\rm pos}+18))$ otherwise, while single-predictor rankings remain fixed.

\subsection*{How screen size limits the shortlist}

A wider screen includes deeper candidates but spreads a fixed audit budget more thinly. The following approximation describes this trade-off using screen size $K$, audit size $n$ and candidate rank $R$.

\begin{proposition}[Mean-field plug-in shortlist approximation]
\label{thm:screen}
Let $f(R) = R^{-1}\sum_{r=1}^R (1 - y_{(r)})$ denote the null fraction among the $R$ highest-scored candidates. Under the deterministic mean-field plug-in approximation replacing the random audited null count above rank $R$ by its expectation $n f(R) R / K$, a uniform audit of size $n$ inside the top $K$ certifies $S(K, n) = (1 - n/K)\,R^*(K, n)$ test candidates, where
\begin{equation}
R^*(K, n) = \max\left\{R \in \{1, \ldots, K\} : f(R) + \frac{K}{n R} \le q\left(1 + \frac{1}{n}\right)\right\}.
\label{eq:screen}
\end{equation}
\end{proposition}

\begin{corollary}[Linear budget scaling of the optimal screen]
\label{cor:optimalK}
Let $k^* = \max\{R : f(R) \le q\}$ be the deepest prefix whose miss fraction is at most $q$, and suppose $f(R) = q + \delta(R - k^*)$ locally above $k^*$ with $\delta > 0$ and $\gamma = \delta k^*$. Approximating $1/(n R^*) \approx 1/(n k^*)$ and neglecting the cap $R \le K$, maximizing $S(K, n)$ over $K$ yields
\begin{align*}
K^*(n) &= \sqrt{n k^*(n\gamma + q)} \\
&= n\sqrt{\gamma k^*(1 + q/[n\gamma])}.
\end{align*}
For $n\gamma \gg q$, this reduces to $K^*(n)\approx n\sqrt{\gamma k^*}$: optimal screen size scales approximately linearly with audit budget $n$ under these assumptions.
\end{corollary}

Combining Proposition~\ref{thm:screen} and Corollary~\ref{cor:optimalK}, the term $K/(nR)$ in Eq.~\eqref{eq:screen} quantifies the p-value resolution penalty of widening the screen at fixed audit budget $n$. Supplementary Note 1 gives the derivation.

For a fixed ordering and known binary labels, we also compute the exact probability that deterministic conformal BH certifies at least $L$ candidates in $O(Kn^2)$ operations via a hypergeometric recursion tracking audited candidates $c$ and audited nulls $a$ down rank $r$ until $r-c\ge L$ and $(a+1)/(n+1)\le q(r-c)/(K-n)$.

\subsection*{Additional assays and audit designs}

Where an approximate calculation is available at cost $1/c$ of a target measurement, both assays are charged to a single budget. The validation-selected escalation rule invokes the cheaper assay when at least ten expensive-equivalent queries remain and the pilot predicts either an empty-shortlist probability above $0.22$ or an expected shortlist size of at most $1.5B$. In dedicated two-fidelity comparisons, the adaptive variant probes top ranks (and deeper ranks in large pools), retaining the initial screen when top yield is already high with few deeper hits and otherwise combining cheap measurements with initial scores to lock a refined screen before drawing a uniform expensive-target audit; conformal p-values use exclusively the expensive target labels so arbitrary bias in the cheaper assay cannot inflate FDR.

\subsection*{Benchmark tasks, splits and comparisons}

Across \texttt{AuditMatML-Bench}, procedures were tuned on 15 validation pools and evaluated once on 16 held-out core test pools, excluding all historical and prospective QE chemical systems from retrospective crystal comparisons and using pretrained potentials on WBM element holdouts. In the standalone four-pool crystal budget sweep (held-out WBM in-distribution, WBM element holdout, OQMD OOD and GNoME OOD), all procedures shared the initial LCB ranking and 400 paired draw seeds at budgets of 10, 25, 50 and 100 target labels per pool, averaging certified recall over draws within each pool and equally across the four pools. Table~\ref{tab:trackdesign} summarizes hit definitions, held-out grouping units and query budgets across the four core tracks.

\begin{table}[!htb]
\caption{Core benchmark design. Budgets are low, standard and high numbers of queries.}
\label{tab:trackdesign}
\small
\begin{tabular}{@{}>{\raggedright\arraybackslash}p{.15\linewidth}>{\raggedright\arraybackslash}p{.34\linewidth}>{\raggedright\arraybackslash}p{.27\linewidth}>{\raggedright\arraybackslash}p{.14\linewidth}@{}}
\toprule
Track & Hit criterion & Held-out unit & Budgets \\
\midrule
Crystals & Stability against the declared hull & Chemical system & 50, 100, 250 \\
Adsorption & Within $0.10$ eV of the adsorbate--surface system's reference minimum & Substrate or adsorbate composition & 15, 25, 40 \\
Frameworks & HSE06 gap $\le2.5$ or $\ge4.0$ eV, by task & Topology & 50, 100, 250 \\
Molecules & DFT gap $\le7.0$ eV or dipole $\ge8.0$ D, by task & Scaffold; size stratum for shift & 50, 100, 250 \\
\bottomrule
\end{tabular}
\end{table}

In the framework track, the held-out test split includes open-shell Fe and Co systems, while molecules were standardized with RDKit~\cite{landrum2026rdkit} and partitioned by Bemis--Murcko scaffold ($\le35$ heavy atoms in distribution, 36--41 for validation shift and $\ge42$ for test shift). Predictor comparisons audited uniformly within the top $5B$, whereas procedure comparisons fixed the pool, budget and random seed under both original rankings and a shared LCB ranking with matched training prior, counting audited hits separately from unaudited shortlist hits, estimating uncertainty via stratified pool-bootstrap intervals and pool-level sign-flip tests, and flagging any pool whose empirical FDR exceeded $q$ by more than $3.5$ standard errors across draws.

Within the crystal track, we evaluated 16 MPtrj-Strict predictors, nine open foundation models and one WBM random-forest baseline alongside four ensembles: strict predictors include M3GNet~\cite{chen2022m3gnet}, Wrenformer (a transformer variant of the coordinate-free Wren model)~\cite{goodall2022wrenformer}, and models from the Allegro and GRACE families~\cite{musaelian2023allegro,bochkarev2024grace}, while open models include ORB~\cite{neumann2024orb}, MatterSim and potentials trained on OMat24~\cite{barrosoluque2024omat24}, tested across $4f$ lanthanide validation holdouts, $5f$ actinide and heavy $6p$ test holdouts, and external Alexandria, OQMD and GNoME pools. On 10,810 QMOF structures we trained regressors on composition and pretrained MOFTransformer and PMTransformer representations~\cite{kang2023pmtransformer,park2023pmtransformer} with paired semilocal and hybrid-DFT gaps, and on 508,877 QMugs molecules we paired two-dimensional descriptors and fingerprints with GFN2-xTB and $\Delta$-learning models (restricting single-fidelity runs to zero-cost inputs). Five standalone functional crystal tasks used out-of-fold predictions from Matbench~\cite{dunn2020matbench} (with exfoliation energies from the JARVIS two-dimensional dataset~\cite{choudhary2017jarvis2d}) across coGN and coNGN~\cite{ruff2024congn}, ALIGNN~\cite{choudhary2021alignn}, CGCNN~\cite{xie2018cgcnn}, MODNet~\cite{debreuck2021modnet} and their standardized mean and LCB ensembles, complemented by extension evaluations on 12 scaffold-split MF-PCBA dose--response bioassays ($\ge25$ confirmed actives each) and 45 ProteinGym mutational assays.

\subsection*{Use of large language models}

The authors used large language model assistants for literature search, software development, running the computational experiments, proofs, manuscript formatting, and reviewing and verifying the reported claims. Every use was directed and checked by the authors, and no task was carried out autonomously. The authors verified the proofs, simulation outputs and first-principles calculations and take responsibility for the manuscript.

\FloatBarrier

\subsection*{Data availability}

All source datasets are public: the Materials Project, WBM as distributed with Matbench Discovery, OQMD, Alexandria, GNoME, OC20-Dense, QMOF, QMugs, Matbench, MF-PCBA and ProteinGym. The study repository contains benchmark splits and predictions, campaign registration, locked shortlists, verification outcomes, computational cost records, results by predictor, pool and audit budget, functional-property cost estimates, pilot escalation diagnostics, Croissant metadata and leakage documentation. The data and instructions for reproducing each analysis are at \url{https://github.com/KurbanIntelligenceLab/AuditMatML}.

\subsection*{Code availability}

The \method{} software and instructions for reproducing the benchmark and prospective campaign are available at \url{https://github.com/KurbanIntelligenceLab/AuditMatML}.

\subsection*{Acknowledgements}

The authors thank Texas A\&M University for funding the computing resources used in this work.

\subsection*{Author contributions}

C.P. conceived the study, developed the statistical theory and \texttt{auditmatml} software, designed and executed the retrospective benchmarks and prospective QE calculations, performed the data analysis, and wrote the original manuscript. M.K. supervised the research, evaluated and validated the materials-science aspects of the study, contributed to the interpretation of the results, and reviewed and edited the manuscript. E.S. provided resources, contributed to the supervision of the research, and reviewed and edited the manuscript. H.K. contributed to the supervision of the research, interpretation of the results, and review and editing of the manuscript. All authors read and approved the final manuscript.

\subsection*{Competing interests}

The authors declare no competing financial or non-financial interests.

\subsection*{Additional information}

\textbf{Supplementary information} accompanies this paper. \textbf{Correspondence and requests for materials} should be addressed to Mustafa Kurban or Hasan Kurban.

\bibliography{refs}

\end{document}


\renewcommand{\thesection}{Supplementary Note~\arabic{section}}
\renewcommand{\thetable}{S\arabic{table}}
\renewcommand{\thefigure}{S\arabic{figure}}
\renewcommand{\theequation}{S\arabic{equation}}
\renewcommand{\thetheorem}{S\arabic{theorem}}
\renewcommand{\theproposition}{S\arabic{proposition}}
\renewcommand{\thelemma}{S\arabic{lemma}}
\setcounter{table}{0}
\setcounter{figure}{0}
\setcounter{theorem}{0}

\begin{center}
{\Large\textbf{Supplementary Information}}\\[0.5em]
{\large Trustworthy materials discovery from machine learning at a fraction of ab initio cost}\\[0.3em]
{Can Polat, Mustafa Kurban, Erchin Serpedin, and Hasan Kurban}
\end{center}
\vspace{0.8em}

\section{Mathematical Proofs of Validity, Screen Scaling, and Multi-Fidelity Guarantees}
\label{app:proofs}

The arguments below separate three decisions: how to sample a fixed candidate pool, how to adapt the screen without reusing pilot candidates, and how to define or refine the labels and scores used for certification. Each result is followed by its proof. The screen-size calculation is a mean-field approximation; the validity results are finite-sample statements under their stated sampling and fitting conditions.

\paragraph{Notation at a glance.}
A hit has label $y_i=1$ and a null (miss) has label $y_i=0$; larger scores $s_i$ favour discovery. The main audit measures candidates in $C$, while $T$ contains the remaining eligible candidates and $R\subseteq T$ is the selected shortlist. The excluded pilot is $P_\tau$. The target $q$ bounds expected false discovery proportion, with the expectation taken over the specified random sampling and tie breaking. Auxiliary sets and quantities are defined within each argument.

\paragraph{Fixed-pool validity.}
Known sampling probabilities let the audit represent the remaining candidates even when historical calibration data are unsuitable. Theorem~\ref{thm:validity} establishes the error bound for the stated weighted sampling design.

Let $D_i$ indicate audit inclusion, $C$ be the audited set and $T$ the remaining eligible candidates. Scores $s_i$ and binary target labels $y_i$ are fixed. For the deterministic weighted rule, $V_i=M y_i-s_i$ for audited candidates and $\hat V_j=-s_j$ for unaudited candidates, where $M=2\max_i|s_i|+1$.

\begin{theorem}[Exact finite-sample validity on a fixed pool]
\label{thm:validity}
Fix a finite pool $(s_i,y_i)_{i=1}^N$ and the design vector $\pi$ before the draw. Exclude units with $\pi_i=0$ and always audit those with $\pi_i=1$ (weight zero). On the remaining units let $w_i=(1-\pi_i)/\pi_i$ and draw the audit subset $A$ with probability proportional to $g(|A|)\prod_{i\in A}w_i^{-1}$. Then weighted conformal selection at level $q \in (0, 1)$ satisfies $\E_D[\FDP(R)] \le q$, where $\FDP(R) = \sum_{j \in R}(1 - y_j)/\max(1, |R|)$.
\end{theorem}

\begin{guidedproof}[Proof]
\proofstep{1. Bound each false-discovery contribution}
For each unaudited unit $j \in T$, let $\hat{R}_j$ denote the Benjamini--Hochberg rejection set obtained by replacing $p_j$ with $0$ and replacing $p_\ell$ ($\ell \in T \setminus \{j\}$) with the auxiliary p-value
\begin{equation}\label{eq:auxiliary}
p_\ell^{(j)} = \frac{\sum_{i \in C} w_i \one\{V_i \le \hat{V}_\ell\} + w_j \one\{\hat{V}_j \le \hat{V}_\ell\}}{\sum_{i \in C} w_i + w_j}.
\end{equation}
Write $k_j=|\hat R_j|\ge1$. Deterministic pruning selects $j$ only if $p_j\le qk_j/m$ and $|R|\ge k_j$, where $m=|T|$. Hence
\begin{equation}\label{eq:fdpbound}
\FDP(R)\le\sum_{j\in T} H_j,\qquad H_j=\frac{\one\{y_j=0,\ p_j\le qk_j/m\}}{k_j}.
\end{equation}

\proofstep{2. Condition on one designated candidate}
Condition on $m>0$ at its realized value. The case $m=0$ gives an empty shortlist. Choose a bookkeeping index $L$ uniformly from $T$ after selection, independently of all other randomness given $T$, and write $T'=T\setminus\{L\}$. Given $m,T'$, let $S$ be the eligible pool outside $T'$. Choosing $L=k$ leaves $C=S\setminus\{k\}$. The factor $1/m$ for designating $k$ and the factor $g(|C|)$ in the sampling law are common to all such choices. Thus
\begin{equation}\label{eq:leftout}
\mathbb P(L=k\mid m,T')=\frac{w_k}{W_S},\qquad W_S=\sum_{i\in S}w_i .
\end{equation}

\proofstep{3. Bound the conditional contribution}
Define $G(v)=\sum_{i\in S}w_i\one\{V_i\le v\}/W_S$. When $y_L=0$, $V_L=\hat V_L$, so $p_L=G(V_L)$ and Eq.~\eqref{eq:auxiliary} gives $p_\ell^{(L)}=G(\hat V_\ell)$ for every $\ell\in T'$. The corresponding BH count $\bar k$ on $\{0\}\cup\{G(\hat V_\ell):\ell\in T'\}$ is fixed given $m,T'$ and equals $k_L$ whenever $L$ is null. By Eq.~\eqref{eq:leftout}, $G$ is the conditional distribution function of $V_L$, so $\mathbb P(G(V_L)\le t\mid m,T')\le t$, including at ties. It follows that
\begin{equation}\label{eq:conditional}
\E[H_L\mid m,T']\le\frac{\mathbb P(G(V_L)\le q\bar k/m\mid m,T')}{\bar k}\le\frac{q}{m}.
\end{equation}

\proofstep{4. Average over the audit}
Given the realized audit, $m\,\E[H_L\mid C]=\sum_{j\in T}H_j$. Averaging Eq.~\eqref{eq:conditional} first over $T'$ at fixed $m$, then over $m$, proves the FDR bound in Eq.~\eqref{eq:fdpbound}.
\end{guidedproof}

\paragraph{Why an adaptive pilot can be excluded.}
The pilot may use its observed labels to choose the screen and decide when to stop. Once that history is fixed and its candidates are excluded, the fresh audit faces a fixed remaining problem.

\begin{guidedproof}[Conditioning argument]
Conditioning on the stopped pilot history $\mathcal F_\tau$ fixes the remaining pool, scores, sampling design and target $q_\tau$. A fresh audit therefore satisfies $\E[\FDP\mid\mathcal F_\tau]\le q_\tau$. Averaging gives $\FDR\le\E[q_\tau]$, hence control at any prespecified $q$ with $q_\tau\le q$.
\end{guidedproof}

\paragraph{Why deterministic certification has a minimum list size.}
The smallest possible deterministic p-value limits how small a nonempty certified shortlist can be. Lemma~\ref{lem:floor} makes that constraint explicit for weighted and equal-weight audits.

\begin{lemma}[Granularity floor on nonempty certified lists]
\label{lem:floor}
Under deterministic p-values of the weighted audit, any nonempty certified shortlist $R \subseteq T$ among $m=|T|$ unaudited candidates satisfies \[ |R| \ge \frac{m}{q}\min_{j \in R} \frac{w_j}{\sum_{i \in C} w_i + w_j} , \]which equals $m/[q(n+1)]$ under an equal-weight audit of size $n = |C|$.
\end{lemma}

\begin{guidedproof}[Proof]
For the granularity bound, combine $p_j\ge w_j/(\sum_{i\in C}w_i+w_j)$ with $p_j\le qk_j/m\le q|R|/m$ for each selected $j$.
\end{guidedproof}

\paragraph{Randomized tie breaking in a uniform screen.}
Randomization distributes each tied-score group's contribution over an interval. The argument below bounds the resulting false-discovery contribution and establishes containment of the deterministic BH shortlist.

\begin{guidedproof}[Proof]
\proofstep{1. Represent tied scores by intervals}
Use the same designated index $L$. Given $m,T'$ and the independent uniforms $U_{T'}$, $L$ is uniform on $S$, of size $n+1$ with $n=|C|$. Partition the nulls in $S$ into equal-score groups in descending order. Give a group of size $h$ with $a$ nulls above it the interval $(a,a+h]$. If $L$ is in this group, its randomized p-value is $t/(n+1)$ for $t=a+hU_L$. The group has probability $h/(n+1)$, so the unconditional mass within these null intervals, given $m,T',U_{T'}$, is $dt/(n+1)$. A positive $L$ contributes zero.

\proofstep{2. Track the rejection threshold}
Let $b(t)\ge1$ be the BH count with $p_L$ set to zero and all other p-values computed with this group supplying $L$. It is constant within each interval. For $\ell\in T'$, removing a high-scoring null subtracts $1$, $U_\ell$ or $0$ from its p-value numerator according as that null scores above, equal to or below $\ell$. Thus the remaining p-values are nondecreasing as $t$ increases, and $b(t)$ is nonincreasing. BH rejects $L$ exactly when\[ t\le x(t)=q(n+1)b(t)/m, \]in which case $|R|=b(t)$. Writing $h_0$ for the number of nulls in $S$, we obtain
\begin{equation}\label{eq:rankbound}
\E\!\left[\frac{\one\{y_L=0,\ L\in R\}}{\max(1,|R|)}\,\middle|\,m,T',U_{T'}\right]
=\frac{q}{m}\int_0^{h_0}\frac{\one\{t\le x(t)\}}{x(t)}\,dt\le\frac{q}{m}.
\end{equation}

\proofstep{3. Integrate and average}
Indeed, the accepted $t$ form an initial interval of length $d$. On its interior $x(t)\ge d$ by monotonicity, so the integral is at most one (zero if $d=0$). Conditional on the realized shortlist and audit, the designated index represents $1/m$ of the FDP in expectation. Averaging Eq.~\eqref{eq:rankbound} and multiplying by $m$ at each fixed $m>0$ gives $\FDR\le q$. Since each randomized p-value is at most its deterministic counterpart, BH also gives the claimed shortlist containment.
\end{guidedproof}

\paragraph{Shortlist approximation and optimal screen size.}
A wider screen admits deeper hits but also increases the p-value penalty at a fixed audit budget. This calculation explains the approximately linear budget scaling under the local mean-field assumptions used in Methods.

\begin{guidedproof}[Derivation]
\proofstep{1. Approximate the passing rank}
In the mean-field approximation, rank $R$ passes BH when \[ [nf(R)R/K+1]/(n+1)\le qR/K . \]The largest passing rank gives the shortlist approximation in Methods. With $f(R)=q+\delta(R-k^*)$ locally, replacing $1/R$ by $1/k^*$ in the penalty term gives \begin{align*} R^*&\approx A-B_0K,\\ A&=k^*+q/(n\delta),\\ B_0&=1/(n\delta k^*). \end{align*}

\proofstep{2. Optimize the screen depth}
For an interior optimum with the rank cap inactive, differentiating $(1-n/K)(A-B_0K)$ gives \[ nA/K^2-B_0=0 . \]Thus \[ K^*=\sqrt{nA/B_0}\approx n\sqrt{\gamma k^*} \] when $n\gamma\gg q$ and $\gamma=\delta k^*$.
\end{guidedproof}

\paragraph{Fixed reference labels and subsystem closure.}
Certification requires a candidate's physical label to be the same on every audit draw. Theorem~\ref{thm:reference} fixes that label against the reference phases and same-system competitors; its proof also explains why including all subsystem competitors recovers the final merged-hull label.

\begin{theorem}[Frozen reference hull and system-complete stability]
\label{thm:reference}
Fix reference set $A$ prior to drawing $D$. For each candidate $i \in [N]$ belonging to chemical system $\mathcal{S}(i)$, define $y_i = \one\{\Delta E_{\mathrm{hull}}(i \mid A \cup \mathcal{M}(i)) \le 10^{-6}\;\mathrm{eV/atom}\}$, where $\mathcal{M}(i) = \{k \in [N] : \mathcal{S}(k) = \mathcal{S}(i)\}$ is the set of all pool candidates sharing $i$'s exact chemical system.

Relaxing all members of $\mathcal{M}(i)$ whenever $D_i = 1$ renders $y_i$ deterministic and independent of $D$, so fixed-pool control guarantees $\E_D[\FDP] \le q$ against $A \cup \mathcal{M}(i)$ (and any unaudited test mate revealed unstable via an audited mate's relaxation may be monotonically withdrawn without inflating FDP).
\end{theorem}

\begin{guidedproof}[Proof]
With $A$ and the pool fixed, relaxing $\mathcal M(i)$ reveals the same system-specific label for $i$ on every draw. Removing a known false discovery can only decrease FDP. Every phase in a convex decomposition of $i$ uses elements from $\mathcal S(i)$, so including all subsystem competitors also gives the label on the final merged hull.
\end{guidedproof}

\paragraph{Refining scores without distinguishing audited nulls.}
Audited hits can improve the ranking while audited misses and unaudited candidates remain pooled symmetrically. Theorem~\ref{thm:optcs} states the fitting condition that preserves the error bound.

\begin{theorem}[Positive-contrasted in-screen score learning]
\label{thm:optcs}
Let $P_\tau$ be any excluded pilot and $S \subseteq [N] \setminus P_\tau$ be any screen of size $K = |S|$ fixed prior to drawing the main audit $C \subset S$ uniformly of size $n$ (or i.i.d.\ uniform Bernoulli inside $S$), with unaudited test complement $T = S \setminus C$.

Partition $C = C_1 \cup C_0$ into audited positives $C_1 = \{i \in C : y_i = 1\}$ and audited nulls $C_0 = \{i \in C : y_i = 0\}$, and define the pooled complement $U_0 = S \setminus C_1 = C_0 \cup T$.

Let $\mathcal{A}$ be any deterministic (or main-draw-independent) score-fitting map taking $\{x_k\}_{k \in S \cup P_\tau}$, the screen positive set $C_1$, the unordered set $U_0$, and optional disjoint pilot labels $(P_\tau, y_{P_\tau})$---treating all units in $U_0 = C_0 \cup T$ symmetrically without distinguishing $C_0$ from $T$---to produce refined scores $\hat{s}_k = \mathcal{A}_k(\{x_\ell\}_{\ell \in S \cup P_\tau}, C_1, U_0, P_\tau, y_{P_\tau})$ for $k \in S$.

Then conformal Benjamini--Hochberg (deterministic or randomized) applied to $\{\hat{s}_k\}_{k \in S}$ at level $q \in (0, 1)$ satisfies $\E[\FDP(R)] \le q$ unconditionally in finite samples.
\end{theorem}

\begin{guidedproof}[Proof]
\proofstep{1. Fix the fitted ranking across null choices}
Condition on the stopped pilot and any independent fitting seed. Within the chosen screen, designate $L$ as above and let $W$ be the screen outside $T'$. Whenever $L$ is null, the audited positives are precisely the positives in $W$. The fitting map sees that same positive set and its same pooled complement for every possible null $L$. The entire fitted ranking is therefore fixed across those choices, and positive choices of $L$ contribute zero.

\proofstep{2. Apply the fixed-ranking bound}
Apply Eq.~\eqref{eq:rankbound} on this common ranking. For deterministic BH, the p-value uses the upper endpoint of each tied interval. The same monotonicity holds with all tie uniforms set to one, and accepting that endpoint contributes at most the interval integral in Eq.~\eqref{eq:rankbound}. Averaging the designated contribution over $L$, then over the audit and pilot, gives $\FDR\le q$.
\end{guidedproof}

\paragraph{Using a cheaper assay to guide an expensive audit.}
An intermediate assay may improve the ranking even when it is biased relative to the target measurement. Proposition~\ref{prop:multifidelity} keeps certification tied to the expensive target labels through a fresh uniform audit of the resulting screen.

\begin{proposition}[Exact FDR validity of nested multi-fidelity audits]
\label{prop:multifidelity}
Let Phase~1 evaluate cheap labels $f_1$ on $n_1$ candidates (drawn via a top screen, two-zone probe, or adaptive pilot-guided screen) and use $(s_0, f_1)$ to define any re-ordered ranking $\tilde{s}$ and Phase~2 screen size $K_2$ on the remaining pool.

If Phase~2 draws $n_2$ candidates uniformly inside the top $K_2$ of $\tilde{s}$, evaluates expensive target labels $y_i = \one\{f_2(x_i) \le \tau\}$, optionally refines $\tilde{s}$ using the positive-contrasted fit on $(C_1, U_0)$, and computes conformal p-values exclusively from $y_i$, then $\E[\FDP] \le q$ with respect to the true expensive target $y$ regardless of arbitrary systematic bias or noise between $f_1$ and $f_2$.
\end{proposition}

\begin{guidedproof}[Proof]
Given the first-phase observations, the remaining pool, ranking and screen are fixed. Uniformly auditing that screen with the expensive target assay gives conditional FDR at most $q$, including under the score refinement just proved. Averaging over the first phase yields the unconditional guarantee.
\end{guidedproof}

\FloatBarrier
\section{Prospective Verification and Benchmark Comparisons}
\label{app:extra}

The benchmark comparisons use the training-and-validation-locked \method{} pipeline. The standalone crystal and functional studies use the single-score protocol with subsystem-complete closure for crystal stability. Fixed-budget ablations isolate individual mechanisms.

\paragraph{Prospective QE campaign: shortlist composition and compute.}
After 50 target-label queries per arm, follow-up calculations confirmed 335 additional stable crystals for \method{}, 21 for historical-prior screening, 336 for the unscreened audit and 156 for the fixed window (Table~\ref{tab:prospective_main}). All arms received the same two-model ORB-v3 + MatterSim-5M LCB ranking; \method{} also received the two model margins and the source-prior arm the WBM training-only two-model LCB prior ($3,925$ crystals). A hit is an independent QE variable-cell confirmation against the declared subsystem-complete hull ($4,606$ frozen MP phases plus $688$ private structures of at most 12 sites, with MP2020 corrections and the 420-phase elemental bridge, $\Delta E_{\mathrm{hull}} \le 10^{-6}\;\text{eV/atom}$).

Verification attempted all $688$ private structures; $682$ converged and $6$ remained unresolved after retry. Depending on their outcomes, the realized fraction of unstable crystals on the full \method{} shortlist was between $10.4\%$ and $15.7\%$. Audit compute for the four arms was $79.65$, $73.56$, $79.96$ and $66.62\;\text{core-h}$ ($147$, $119$, $146$ and $136$ structures), rising to $458.26$, $92.48$, $458.26$ and $272.32\;\text{core-h}$ ($688$, $154$, $688$ and $424$ structures) with verification of the full shortlist. Deduplicated across arms, the audits used $247$ structures ($144.87\;\text{core-h}$). The $60/300\;\text{Ry}$ recheck of the $16$ targets within $0.30\;\text{meV/atom}$ of the hull cost a further $138.32\;\text{core-h}$ across $70$ structures; $9$ of $14$ resolved rechecks were sign-concordant, with median $|\Delta\Delta E_{\mathrm{hull}}| = 0.65\;\text{meV/atom}$.\par

\begin{table}[!htb]
\centering
\caption{Prospective QE verification on 484 published GNoME structures. All four arms received the same initial ranking and 50 target-label queries at $q=10\%$. Resolved at lock counts shortlisted crystals already settled by competing-phase calculations, with stable hits reported separately. QE verification after shortlist lock established the new confirmations. Candidates with unresolved closures count as unconfirmed, and the FDP range spans their possible outcomes over the entire locked shortlist. The preregistered primary gain of \method{} over source-prior screening is 314 new confirmations.}
\label{tab:prospective_main}
\small
\setlength{\tabcolsep}{2.2pt}
\begin{tabular}{lrrrrrrr}
\toprule
Arm & \shortstack[r]{Audited\\positives} & \shortstack[r]{Locked\\shortlist} & \shortstack[r]{Resolved\\at lock} & \shortstack[r]{Hits\\at lock} & \shortstack[r]{Unmeasured\\at lock} & \shortstack[r]{New\\confirmations} & \shortstack[r]{Locked-list\\FDP (\%)} \\
\midrule
\method{} & 48/50 & 434 & 35 & 31 & 399 & 335 & 10.4--15.7 \\
Source prior & 48/50 & 31 & 10 & 9 & 21 & 21 & 3.2 \\
Unscreened & 48/50 & 434 & 34 & 30 & 400 & 336 & 10.4--15.7 \\
Fixed top-$5B$ & 49/50 & 200 & 24 & 21 & 176 & 156 & 4.5--11.5 \\
\bottomrule
\end{tabular}
\end{table}

\paragraph{Score choice across repositories.}
We compared median consensus, a disagreement-penalizing lower confidence bound (LCB), and supervised cross-pool scores at $q=10\%$ and budgets of 50 and 100 labels. WBM used five random $50/50$ chemical-system splits under subsystem-complete closure and 1,000 draws, except 999 for the five-potential supervised score at 50 labels. Ridge logistic regression used about 23,600 labelled systems and either all 13 potentials plus their spread or the five strong potentials. Alexandria and bridged OQMD used 200 draws; their supervised score trained on 47,339 WBM structures using the three shared potentials, CHGNet, SevenNet-0 and MACE-MP-0.

The five-model LCB produced the largest mean certified shortlist on all three repositories at both budgets. At 100 labels on WBM, it certified $1,570.4\pm13.2$ candidates versus $1,494.0\pm19.0$ for median consensus and $1,435.9\pm20.5$ for the five-potential supervised score, with uncertainty reported as standard errors. Comparisons using only the same three shared potentials favoured LCB on Alexandria at both budgets and OQMD at 50 labels; at 100 labels on OQMD, the supervised score certified 366.6 candidates versus 352.6 for LCB. The full reported comparisons are retained in the repository.

\paragraph{Historical QE developmental rounds.}
In a developmental QE round, 11 of the 12 candidates shortlisted against the restricted MP hull ($\leq 8$ atoms per cell) lay 20--390~meV/atom above larger-cell competitors on the full-cell MP/WBM hull. We therefore fixed the reference phases and energy correction before the prospective audit.

\paragraph{Procedure leaderboard.}
We compared ten screening procedures with \method{} at the standard budget on four core tracks. Across nine held-out out-of-distribution (OOD) pools, \method{} achieved the highest average certified recall among FDR-controlling procedures ($31.1\%$) under both the original and shared rankings (Table~\ref{tab:auditbench_leaderboard}). Borrowed calibration reached $38.5\%$ recall in that comparison and crossed the excess-FDR threshold in 12 validation and 12 test pools.

\begin{table}[!htb]
\centering
\caption{Selection procedures on the four core tracks under original and matched rankings. Standard budget, $q=10\%$, 200 paired draws per pool. The first four numeric columns give OOD test certified recall (\%) per track, followed by equal-track macro recall, OOD test FDR and FDR conditional on a non-empty shortlist, the empty-shortlist rate, pools flagged for excess FDR on validation / test (of $15/16$), the paired gain $\Delta_{\mathrm{OOD}}$ of \method{} over the row and its two-sided sign-flip $p_{\mathrm{OOD}}$. In the lower block every procedure starts from the same ensemble LCB ranking and matched training prior; the greedy, \method{} and oracle rows are identical in both blocks and are listed once. Against the matched source-prior screen the paired-draw test gives $p=0.030$, with positive gains on 7 of 9 OOD pools.}
\label{tab:auditbench_leaderboard}
\resizebox{\textwidth}{!}{%
\begin{tabular}{llrrrrrrrrrrr}
\toprule
Procedure & Family & Cryst.\ OOD & Ads.\ OOD & MOF OOD & Mol.\ OOD & ID test (\%) & OOD test (\%) & OOD FDR / Cond.\ (\%) & OOD Empty (\%) & Viol.\ ($15/16$) & $\Delta_{\mathrm{OOD}}$ (pp) & $p_{\mathrm{OOD}}$ \\
\midrule
\multicolumn{13}{l}{\itshape Original rankings} \\
Greedy top-$B$ (no unaudited shortlist) & Unguaranteed & 0.0 & 0.0 & 0.0 & 0.0 & 0.0 & 0.0 & 0.0 / 0.0 & 100.0 & 0 / 0 & +31.1 & 0.004 \\
Plug-in probability slice & Unguaranteed & 41.3 & 81.6 & 0.7 & 6.5 & 30.4 & 32.5 & \textbf{12.6} / 26.1 & 19.0 & \textbf{8 / 7} & -1.4 & 0.523 \\
Empirical Bayes local FDR & Unguaranteed & 28.1 & 73.6 & 0.1 & 3.1 & 23.6 & 26.2 & 9.8 / 11.5 & 23.2 & \textbf{3 / 7} & +4.9 & 0.246 \\
Active UCB + conformal & Unguaranteed & 5.8 & 81.4 & 0.0 & 0.0 & 19.1 & 21.8 & 6.0 / 21.0 & 67.4 & \textbf{1 / 2} & +9.3 & 0.129 \\
\midrule
Borrowed calibration & Borrowed & 10.4 & 99.6 & 21.2 & 2.1 & 38.4 & 33.3 & \textbf{18.3} / 28.3 & 18.0 & \textbf{7 / 10} & -2.2 & 0.738 \\
\midrule
Unscreened & Conformal & 24.4 & 74.7 & 0.4 & 0.0 & 21.0 & 24.9 & 9.9 / 30.1 & 46.6 & 0 / 0 & +6.3 & 0.004 \\
Fixed top-$5B$ & Conformal & 24.4 & 30.8 & 0.4 & 1.7 & 22.4 & 14.3 & 7.7 / 21.7 & 29.6 & 0 / 0 & +16.8 & 0.020 \\
Source prior & Conformal & 29.9 & 72.2 & 0.3 & 1.8 & 22.6 & 26.0 & 9.4 / 26.6 & 35.6 & 0 / 0 & +5.1 & 0.027 \\
\midrule
Power-tilted WCS & Weighted conformal & 14.4 & 0.4 & 0.0 & 0.4 & 1.9 & 3.8 & 1.6 / 13.9 & 85.9 & 0 / 0 & +27.3 & 0.004 \\
Constrained Neyman WCS & Weighted conformal & 11.4 & 9.8 & 0.2 & 0.2 & 4.0 & 5.4 & 1.2 / 12.1 & 90.6 & 0 / 0 & +25.7 & 0.004 \\
\midrule
\textbf{\method{}} & \method{} & 43.2 & 78.3 & 1.8 & 1.3 & 25.9 & 31.1 & 8.6 / 22.6 & 30.3 & 0 / 0 & --- & --- \\
\midrule
Oracle screen (ceiling) & Ceiling & 45.0 & 78.9 & 2.3 & 1.4 & 26.3 & 31.9 & 9.0 / 22.4 & 26.9 & 0 / 0 & --- & --- \\
\midrule
\multicolumn{13}{l}{\itshape Matched LCB ranking and matched training prior} \\
Plug-in probability slice & Unguaranteed & 39.2 & 84.4 & 3.9 & 5.0 & 32.1 & 33.1 & \textbf{15.2} / 26.0 & 14.4 & \textbf{7 / 6} & -2.0 & 0.488 \\
Empirical Bayes local FDR & Unguaranteed & 38.7 & 75.5 & 1.4 & 2.1 & 26.5 & 29.4 & 10.1 / 26.5 & 20.2 & \textbf{2 / 3} & +1.7 & 0.559 \\
Active UCB + conformal & Unguaranteed & 14.3 & 83.6 & 0.1 & 0.0 & 19.5 & 24.5 & 6.6 / 10.8 & 60.8 & \textbf{2 / 2} & +6.7 & 0.238 \\
Borrowed calibration & Borrowed & 19.4 & 99.8 & 32.2 & 2.7 & 46.7 & 38.5 & \textbf{24.6} / 28.5 & 8.3 & \textbf{12 / 12} & -7.4 & 0.504 \\
Unscreened & Conformal & 30.4 & 79.3 & 2.2 & 0.1 & 22.5 & 28.0 & 9.4 / 26.9 & 42.0 & 0 / 0 & +3.2 & 0.234 \\
Fixed top-$5B$ & Conformal & 31.8 & 32.1 & 1.9 & 1.3 & 25.3 & 16.8 & 6.2 / 20.6 & 26.0 & 0 / 0 & +14.4 & 0.051 \\
Source prior & Conformal & 42.9 & 76.1 & 2.0 & 1.1 & 25.8 & 30.5 & 8.8 / 23.6 & 31.1 & 0 / 0 & +0.6 & 0.207 \\
Power-tilted WCS & Weighted conformal & 20.7 & 0.1 & 0.3 & 0.3 & 3.4 & 5.4 & 1.7 / 5.9 & 83.0 & 0 / 0 & +25.8 & 0.004 \\
Constrained Neyman WCS & Weighted conformal & 14.2 & 10.2 & 0.7 & 0.1 & 4.5 & 6.3 & 1.3 / 16.2 & 88.0 & 0 / 0 & +24.9 & 0.012 \\
Design only & Design & 41.8 & 78.3 & 1.7 & 1.0 & 25.8 & 30.7 & 8.7 / 24.8 & 31.0 & 0 / 0 & +0.4 & 0.039 \\
\bottomrule
\end{tabular}}
\end{table}

\paragraph{Empirical validity across audit designs.}
Across 20 audit designs and 2,000 draws per design, placing misses at the 300 highest ranks of a 10,000-candidate pool produced almost no discoveries at the $10\%$ FDR target.

\paragraph{Component ablation.}
At the standard budget, adapting the screen depth on a single predictor raised average OOD certified recall from $14.3\%$ with a fixed window to $26.3\%$. Starting from the ensemble LCB ranking raised recall to $30.7\%$, and refining that ranking within the screen brought it to $31.1\%$, compared with $31.9\%$ for the oracle screen (Table~\ref{tab:auditmatml_ablation}). Each comparison used the same pools and paired audit seeds. Across 15 validation pools at the standard budget, mean certified recall under the original rankings was $28.75\%$ for uniform auditing within the adaptive screen, $5.54\%$ for Neyman allocation and $5.21\%$ for tilting toward the decision boundary, averaging equally over tracks and the in-distribution and out-of-distribution splits. An audited miss with low inclusion probability carries a large weight and can raise conformal p-values for lower-ranked candidates.

\begin{table}[!htb]
\centering
\caption{Component ablation on nine held-out OOD core pools at $q=10\%$, with 200 paired draws and equal-track averaging. Rows add adaptive screening, the LCB ensemble and in-screen score refinement. Low, standard and high budgets are 15/25/40 labels for adsorption and 50/100/250 elsewhere. Recall is certified recall; all values are percentages. No row was flagged for excess FDR on the 15 validation or 16 core test pools at any tier. The oracle is the single-score screen ceiling. Full ID, model-OOD, conditional-FDR, empty-list and significance results are retained in the repository.}
\label{tab:auditmatml_ablation}
\small
\setlength{\tabcolsep}{4pt}
\begin{tabular}{lrrrrrr}
\toprule
 & \multicolumn{2}{c}{Low} & \multicolumn{2}{c}{Standard} & \multicolumn{2}{c}{High} \\
\cmidrule(lr){2-3}\cmidrule(lr){4-5}\cmidrule(lr){6-7}
Variant & Recall & FDR & Recall & FDR & Recall & FDR \\
\midrule
Fixed top-$5B$ & 8.4 & 7.3 & 14.3 & 7.7 & 20.0 & 7.9 \\
Adaptive screen & 21.7 & 8.1 & 26.3 & 9.2 & 27.4 & 9.4 \\
$+$ LCB ensemble & 25.6 & 7.8 & 30.7 & 8.7 & 31.7 & 9.3 \\
\textbf{Full \method{}} & 25.6 & 7.9 & 31.1 & 8.6 & 32.2 & 9.2 \\
Oracle screen & 30.5 & 9.4 & 31.9 & 9.0 & 32.2 & 9.3 \\
\bottomrule
\end{tabular}
\end{table}

\paragraph{Screen size versus audit budget.}
On a synthetic pool of 60,000 candidates, the largest rank meeting the target null fraction was $k^*=955$. Of seven tested screen depths, the largest mean certified list over 200 draws occurred at $1.5k^*$ for 50 audit labels, $3k^*$ for 200 labels and $10k^*$ for 1,000 labels (715, 796 and 787 candidates, respectively).

\paragraph{Comparison with CrystalJev.}
We compared \method{} with the CrystalJev random-slice rules on the same seven crystal rankings. At 50 labels, \method{} shortlisted a mean of 485.0 true hits on the OOD split versus 10.7 for the random-slice conformal rule. At 595 labels, the corresponding means were 647.1 and 614.4 on the OOD split and 115.8 and 120.1 on the in-distribution split (Table~\ref{tab:crystaljev_matched}). The CrystalJev plug-in probability cutoff exceeded the nominal FDR on average at every in-distribution budget tested.

\begin{table}[!htb]
\centering
\caption{Matched-budget comparison with CrystalJev random-slice rules on WBM. ID test ($N=7,659$) and OOD test ($N=17,896$), $q=10\%$, 200 paired draws; $B=595$ matches the CrystalJev Stage-3 slice. Each row averages seven rankings scored identically by all three rules (CHGNet, MACE-MP-0, SevenNet-0, MatterSim-5M, ORB-v3, eSEN-30M-OAM and the open top-5 LCB ensemble). The displayed budgets are 50 labels and the original-study budget of 595; results at 100 and 250 labels and empty-list rates are retained in the repository. True is the mean number of true positives in the shortlist; Mean FDR averages rankings; Max FDR is the largest single-ranking value.}
\label{tab:crystaljev_matched}
\small
\begin{tabular*}{\linewidth}{@{\extracolsep{\fill}}llrrr@{}}
\toprule
Tier & $B$ & True & Mean FDR (\%) & Max FDR (\%) \\
\midrule
\multicolumn{5}{l}{\itshape Unscreened conformal slice} \\
ID test & 50 & 1.0 & 10.8 & 14.1 \\
ID test & 595 & 120.1 & 10.3 & 11.2 \\
OOD test & 50 & 10.7 & 10.0 & 11.5 \\
OOD test & 595 & 614.4 & 9.5 & 10.3 \\
\midrule
\multicolumn{5}{l}{\itshape Plug-in probability cutoff} \\
ID test & 50 & 160.0 & 21.3 & 43.1 \\
ID test & 595 & 152.6 & 19.2 & 41.5 \\
OOD test & 50 & 699.2 & 12.7 & 22.8 \\
OOD test & 595 & 712.5 & 10.2 & 17.6 \\
\midrule
\multicolumn{5}{l}{\itshape \method{} (same score)} \\
ID test & 50 & 93.8 & 9.9 & 13.1 \\
ID test & 595 & 115.8 & 10.1 & 11.1 \\
OOD test & 50 & 485.0 & 8.2 & 9.8 \\
OOD test & 595 & 647.1 & 9.4 & 9.7 \\
\bottomrule
\end{tabular*}
\end{table}

\paragraph{Extension tracks.}
A hit in MF-PCBA is a compound confirmed active by a dose--response assay. In ProteinGym, a hit is a variant whose measured effect meets the assay's experimental threshold. At the same 100-label budget, \method{} recovered $40.5\%$ and $47.5\%$ of hits on the respective OOD test pools, the highest certified recall among procedures with no pool flagged for excess FDR (Table~\ref{tab:auditbench_extensions}).

\begin{table}[!htb]
\centering
\caption{Extension tracks: MF-PCBA bioassays (12 pools) and ProteinGym DMS assays (45 pools). $B=100$, $q=10\%$, 200 paired draws. These tracks test biological hit confirmation and are reported apart from the four core tracks. Columns follow the leaderboard: certified recall, audited and certified counts, FDR and conditional FDR, empty-shortlist rate and pools flagged for excess FDR.}
\label{tab:auditbench_extensions}
\resizebox{\textwidth}{!}{%
\begin{tabular}{llrrrrrrr}
\toprule
Extension track & Procedure & ID test Recall (\%) & OOD test Recall (\%) & OOD test Audited & OOD test Certified & OOD test FDR / Cond.\ (\%) & OOD test Empty (\%) & Pool Viol.\ \\
\midrule
MF-PCBA ($12$ SD$\to$DR bioassays) & Plug-in probability slice & 12.7 & 39.3 & 77.6 & 436.9 & 7.8 / 9.5 & 16.7 & \textbf{2} \\
 & Borrowed calibration & 56.3 & 30.8 & 0.0 & 302.2 & \textbf{12.9} / 12.9 & 0.0 & \textbf{5} \\
 & Unscreened & 10.1 & 40.4 & 77.6 & 445.6 & 8.8 / 11.4 & 18.7 & 0 \\
 & Fixed top-$5B$ & 12.7 & 21.3 & 85.5 & 229.3 & 7.2 / 8.9 & 13.7 & 0 \\
 & Source prior & 11.4 & 37.9 & 81.3 & 418.4 & 8.4 / 10.7 & 18.7 & 0 \\
 & Constrained Neyman WCS & 4.7 & 26.4 & 80.5 & 294.2 & 4.4 / 12.6 & 59.5 & 0 \\
 & \textbf{\method{}} & 11.9 & 40.5 & 78.2 & 446.6 & 8.8 / 11.4 & 18.5 & 0 \\
\midrule
ProteinGym ($45$ manual DMS assays) & Plug-in probability slice & 48.2 & 49.4 & 46.1 & 2561.5 & 8.3 / 8.7 & 5.0 & \textbf{8} \\
 & Borrowed calibration & 0.0 & 0.0 & 0.0 & 0.1 & 0.0 / 0.0 & 94.3 & 0 \\
 & Unscreened & 42.6 & 46.4 & 46.1 & 2441.4 & 8.8 / 17.4 & 28.3 & 0 \\
 & Fixed top-$5B$ & 8.8 & 9.5 & 81.5 & 268.3 & 3.9 / 5.0 & 9.2 & 0 \\
 & Source prior & 27.7 & 29.1 & 78.9 & 1485.3 & 5.2 / 6.0 & 7.5 & 0 \\
 & Constrained Neyman WCS & 22.4 & 24.9 & 63.2 & 1514.7 & 3.7 / 10.4 & 61.2 & 0 \\
 & \textbf{\method{}} & 39.7 & 47.5 & 67.5 & 2402.3 & 9.4 / 11.4 & 12.7 & 0 \\
\bottomrule
\end{tabular}}
\end{table}

\paragraph{Stricter and looser FDR targets.}
At the standard audit budget, we compared targets of $5\%$, $10\%$ and $20\%$ on seven held-out OOD pools covering the WBM element holdout, OQMD, the two OC20 tasks, QMOF wide-gap frameworks and the two QMugs tasks, using 200 paired draws and equal-track averaging. \method{} achieved certified recall of $18.2\%$, $32.3\%$ and $44.9\%$, with empirical FDR of $4.4\%$, $8.4\%$ and $18.3\%$, respectively. Its advantage over historical-prior screening was largest at the strictest target: 7.1 percentage points at $q=5\%$, compared with 4.2 and 3.0 points at the higher targets. None of the procedures in this sensitivity comparison was flagged for excess FDR at these targets, including on the two additional ID test pools. Detailed comparator results are retained in the repository.

\paragraph{Yield per expensive calculation.}
Confirmed hits per expensive calculation ranged from 1.14 on the WBM element holdout to 17.24 on high-dipole molecules (Table~\ref{tab:compute_yield}). The crystal denominator counts all relaxations needed to evaluate competing phases. For frameworks and molecules, it includes the cheaper assay at its cost in expensive-equivalent queries. The net savings are reported in VASP relaxation CPU-hours for crystals, VASP self-consistency steps for adsorption and target-equivalent CPU-hours for frameworks and molecules.

\begin{table}[!htb]
\centering
\caption{Confirmed hits per expensive calculation on held-out pools. Standard budget, $q=10\%$, 200 draws. Yield is the number of confirmed hits divided by the expensive-equivalent calculations spent, so that verifying candidates one at a time gives at most one. Crystal rows count every relaxation needed for the subsystem closure. Confirmed hits in the crystal and adsorption rows include those found during the audit. Framework and molecule rows use the adaptive two-assay procedure and charge the cheap assay to the same budget. Net saving is the cost of computing the confirmed shortlist hits directly minus the cost spent, in the unit shown.}
\label{tab:compute_yield}
\small
\setlength{\tabcolsep}{5pt}
\begin{tabular}{llrrr}
\toprule
Held-out pool & Cost unit & \shortstack[r]{Confirmed\\hits} & \shortstack[r]{Yield per\\calculation} & Net saving \\
\midrule
WBM ($5f/6p$) & VASP relaxation CPU-h & 570.6 & 1.14 & --- \\
OQMD & VASP relaxation CPU-h & 438.9 & 4.26 & 6,688 \\
OC20 AdsorbML & VASP SCF steps & 271.5 & 10.86 & $2.88\times10^{7}$ \\
OC20 chemisorption & VASP SCF steps & 252.8 & 10.11 & $2.73\times10^{7}$ \\
QMOF wide gap & HSE06-equivalent CPU-h & 671.8 & 6.72 & 205,852 \\
QMugs high dipole & DFT-equivalent CPU-h & 1,724.4 & 17.24 & 650 \\
\bottomrule
\end{tabular}
\end{table}

\paragraph{Calibration transfer.}
At a $10\%$ FDR target, borrowed calibration failed across crystal repositories, catalyst slabs and protein assays. Across four crystal transfers, the maximum borrowed-calibration FDR over available predictors ranged from $27.0\%$ to $64.5\%$, while target-audit means over available predictors ranged from $1.0\%$ to $6.7\%$ with 300 labels. For OC20, 100-label target audits reduced FDR from $12.6$--$14.7\%$ to $8.5$--$8.8\%$ across the ensemble, eSCN and SCN pipelines. For RASH-to-CALM1 and RASH-to-TPK1 transfer, FDR fell from $41.3\%$ and $48.7\%$ to $10.7\%$ and $9.7\%$, respectively, with 100 target labels. The CALM1 estimate was within one Monte Carlo standard error of 1.2 percentage points from the target. Full transfer results are retained in the repository.

\section{Subsystem-Complete WBM Scaling and Standalone Functional DFT Compute-Savings Study}
\label{app:functional}

On 48,772 WBM candidates from substitution steps 4--5, each audited crystal required relaxing its competing phases as well. At a $10\%$ FDR target, raising the five-model LCB audit budget from 50 to 500 labels increased the mean number of stable crystals on the shortlist from 2,745.8 to 3,327.4, while yield per relaxation fell from 6.92 to 1.05 (Table~\ref{tab:wbm_main}). Across all listed budgets and predictors, the shortlist hit counts and FDR agreed with those evaluated against the final merged hull.

\begin{table}[!htb]
\centering
\caption{Subsystem-complete verification on 48,772 WBM crystals at $q=10\%$. LCB rows show budget scaling; median consensus and eSEN provide comparisons at $B=100$. Relaxed counts all required relaxations, Certified counts all shortlisted candidates, True counts stable shortlist hits and True/relax gives yield per relaxation. Means over 1,000 draws, with standard errors where shown. Full predictor and target-level results are retained in the repository.}
\label{tab:wbm_main}
\small
\setlength{\tabcolsep}{2.5pt}
\begin{tabular}{lrrrrrr}
\toprule
Predictor & $B$ & Relaxed & Certified & True & FDR (\%) & True/relax \\
\midrule
Five-model LCB & 50 & 397.0 & $\mathbf{3,066.7 \pm 47.0}$ & 2,745.8 & $8.81 \pm 0.24$ & \textbf{6.92} \\
Five-model LCB & 100 & 762.6 & $\mathbf{3,539.3 \pm 28.7}$ & 3,179.2 & $9.20 \pm 0.14$ & \textbf{4.17} \\
Five-model consensus & 100 & 766.3 & $3,251.7 \pm 42.7$ & 2,909.8 & $8.88 \pm 0.14$ & 3.80 \\
eSEN-30M-OAM & 100 & 758.5 & $3,078.3 \pm 50.5$ & 2,747.1 & $8.68 \pm 0.16$ & 3.62 \\
Five-model LCB & 200 & 1,437.8 & $\mathbf{3,698.2 \pm 18.1}$ & 3,319.7 & $9.82 \pm 0.12$ & 2.31 \\
Five-model LCB & 500 & 3,166.8 & $\mathbf{3,714.8 \pm 18.4}$ & 3,327.4 & $9.97 \pm 0.11$ & 1.05 \\
\bottomrule
\end{tabular}
\end{table}

\begin{figure}[H]
\centering
\includegraphics[width=\textwidth]{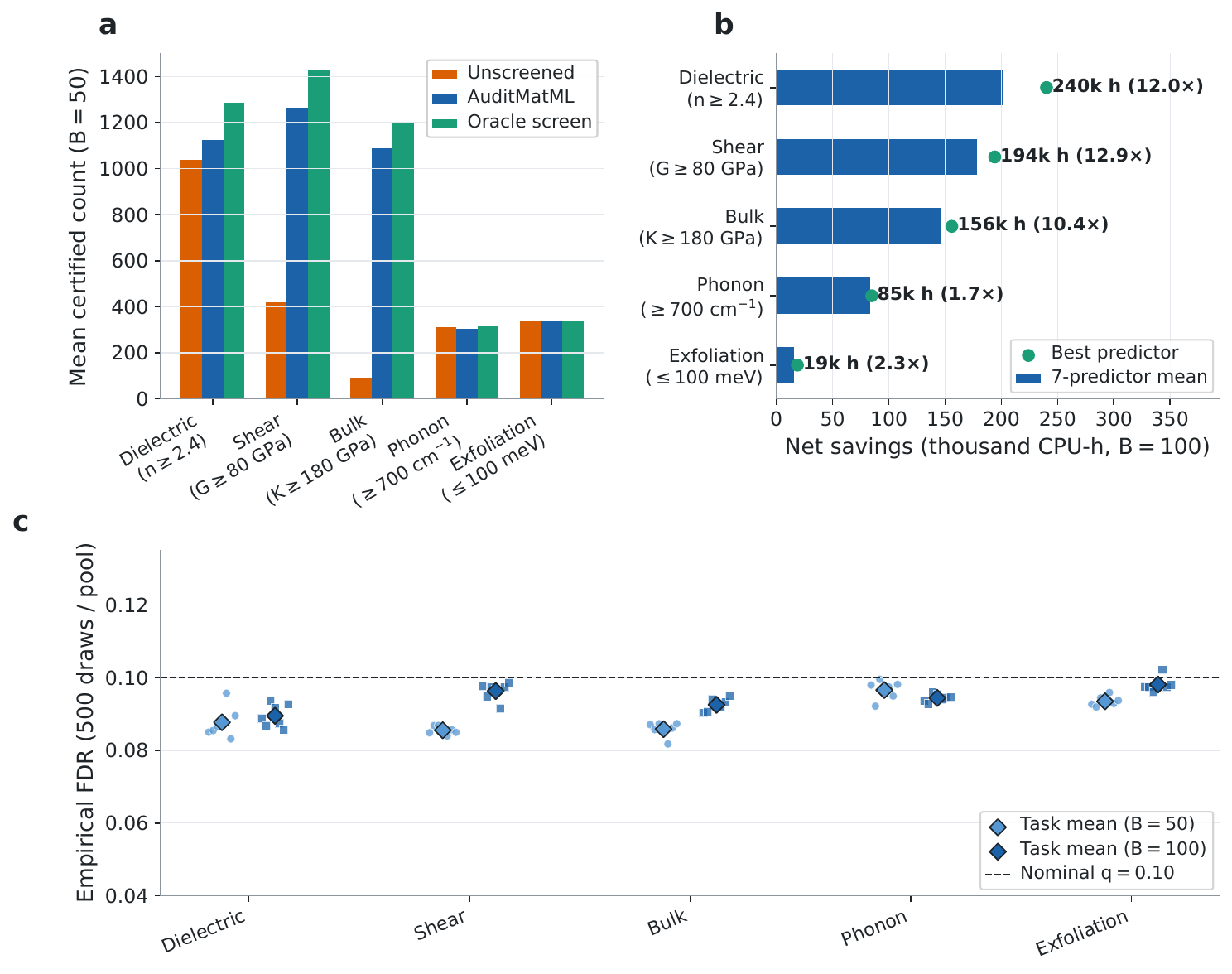}
\caption{Functional DFT screening on five Matbench tasks ($q=10\%$, 500 draws). \textbf{a}, Mean certified count across seven rankings at $B=50$. \textbf{b}, Net CPU-hours saved at $B=100$, deducting the audit cost. Bars show predictor means and markers show the best predictor. \textbf{c}, Empirical FDR for each ranking and task at both budgets. Diamonds mark task means.}
\label{fig:functional}
\end{figure}

{\interlinepenalty=10000
Across five Matbench tasks and seven out-of-fold rankings, the single-score procedure recovered $94.4\%$ to $100.2\%$ of the oracle yield at 100 labels. Empirical FDR ranged from $8.55\%$ to $9.81\%$ over both budgets. At 50 labels, the screen certified $3.0$ and $12.0$ times the unscreened yield for shear and bulk modulus, with $3.6$ and $17.0$ times as many true hits. Estimated costs were 200 CPU-hours for dielectric response, 150 for either modulus, 500 for phonons and 80 for exfoliation. Net savings, defined as (true shortlist hits minus audit budget) times the cost per calculation, reached 240,128 CPU-hours for dielectric response (Fig.~\ref{fig:functional}).\par}

